\documentclass[10pt,twocolumn,letterpaper]{article}
\usepackage[pagenumbers]{cvpr}
\usepackage{amsmath,amssymb}
\usepackage{algorithm}
\usepackage{algorithmic}
\usepackage{booktabs}
\usepackage{multirow}
\usepackage{placeins}
\usepackage{colortbl}
\usepackage{tabularx}
\usepackage{arydshln}
\usepackage{graphicx}
\usepackage{tikz}
\usetikzlibrary{positioning,arrows.meta}
\usepackage{xcolor}
\usepackage{fontawesome5}

\definecolor{cvprblue}{rgb}{0.21,0.49,0.74}
\definecolor{captionguidance}{HTML}{164A80}
\DeclareRobustCommand{\CaptionGuidance}[1]{\textcolor{captionguidance}{#1}}
\usepackage[pagebackref,breaklinks,colorlinks,allcolors=cvprblue]{hyperref}

\title{SafeTraj: Watermarking the Vision-Action Binding in Embodied Trajectories}
\author{
Rui Ma$^{1}$ \quad
Peidong Jia$^{1}$ \quad
Fangyuan Zhao$^{1}$ \quad
Wanjing He$^{2}$ \quad
Feihu Jin$^{1}$ \quad
Shanghang Zhang$^{1,\text{\tiny\faEnvelope[regular]}}$ \\[4pt]
{\normalsize $^{1}$State Key Laboratory of Multimedia Information Processing, School of Computer Science, Peking University}\\
{\normalsize $^{2}$International School, University of Post and Telecommunications}
}

\begin{document}
\makeatletter
\g@addto@macro\@maketitle{%
\begin{minipage}{\textwidth}
\captionsetup{hypcap=false}

  \centering
  \includegraphics[width=\textwidth]{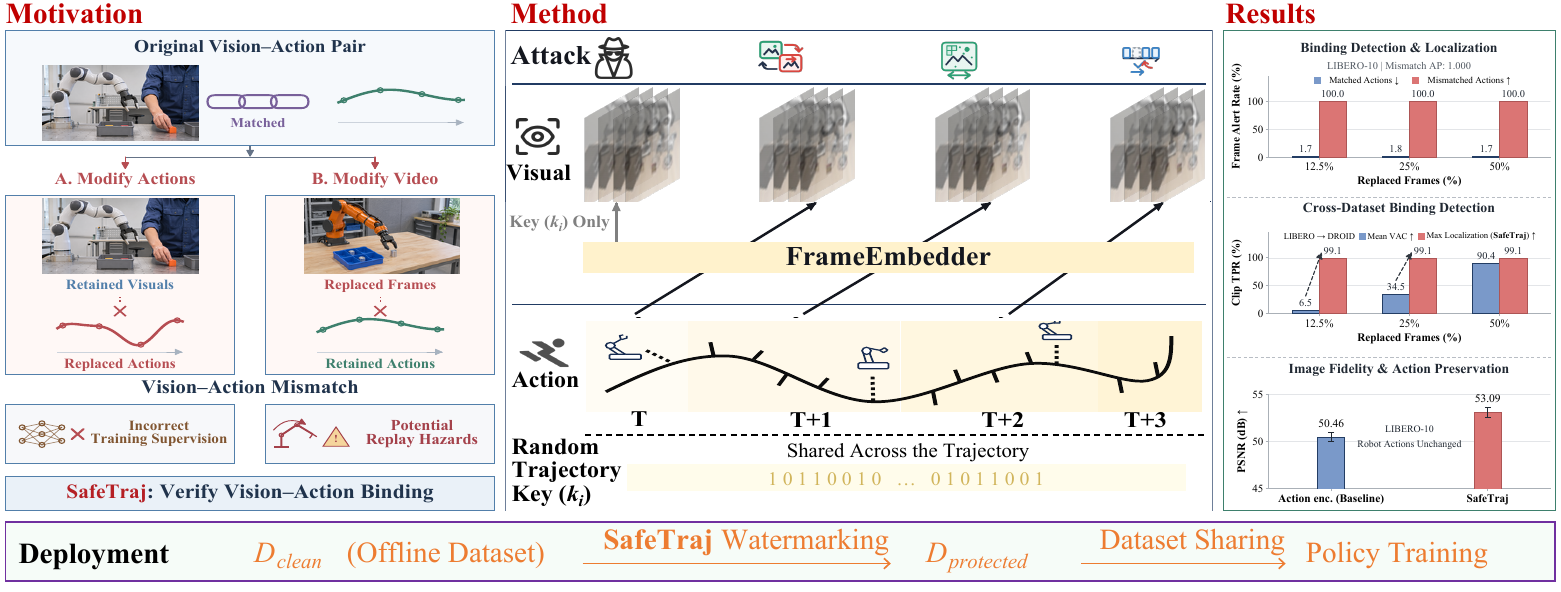}
  \captionof{figure}{\textbf{SafeTraj: Verifying vision--action binding in embodied trajectories.}}
  \label{fig:teaser}
\end{minipage}
\vspace{12pt}
}
\makeatother
\maketitle
\begingroup
\renewcommand\thefootnote{}%
\footnotetext{Email: \texttt{ruima@pku.edu.cn}. \textsuperscript{\tiny\faEnvelope[regular]}\,Corresponding author: Shanghang Zhang (\texttt{shanghang@pku.edu.cn}).}%
\endgroup
{
\begin{abstract}
Correct correspondence between visual observations and robot actions is fundamental to using embodied trajectory data effectively. An attacker can modify the accompanying actions or replace visual segments, disrupting this correspondence and introducing incorrect training supervision or potential hazards during robot replay. We present \textbf{SafeTraj}, a framework that verifies vision--action bindings through action-conditioned visual watermarks while preserving robot actions. Before dataset release, it embeds representations of executed action chunks into subsequent visual observations. During verification, it compares recovered representations with those of the accompanying action chunks and combines per-frame consistency with visual context to localize frames carrying mismatched action information. On LIBERO, SafeTraj achieves 100\% mismatch detection at a 1.67\% false-alarm rate and a mean watermarked-image PSNR of 53.09\,dB while preserving other audited data; DROID experiments further demonstrate cross-dataset detection and localization capabilities. These results support the use of SafeTraj to verify vision--action bindings in shared embodied datasets before policy training and action replay.
\end{abstract}
}

{
\section{Introduction}

Embodied trajectories record a robot's visual observations and corresponding actions in a given scene, providing data for policy learning and action replay. Collecting such data requires human, hardware, and task-design effort~\cite{zhao2023learning,walke2023bridgedata,liu2023libero,mandlekar2024mimicgen}, motivating data sharing and use across institutions~\cite{open_x_embodiment_collaboration2024open}. During data sharing, however, visual observations and accompanying actions can be modified independently: an attacker can retain the visual recording while modifying the actions, or retain the actions while replacing visual segments. These operations disrupt the original vision--action correspondence, and verifying visual provenance alone cannot establish whether this correspondence remains intact.

Vision--action mismatches can cause a model to learn from incorrect observation--action pairs and introduce potential hazards during robot replay. Replaced actions may produce motion inconsistent with the visual recording, while modified visuals may conceal the actual environment in which the actions were executed, leading users to misjudge replay conditions and increasing the risk of collisions or human injury. Checking vision--action correspondence is therefore necessary before using embodied trajectories for model training or replay on physical robots. We investigate how to detect disruptions to an established vision--action binding while modifying only visual observations and keeping robot actions unchanged. Figure~\ref{fig:teaser} illustrates these two types of mismatch and their potential consequences.

Existing image and video watermarking methods can recover embedded watermarks~\cite{zhu2018hidden,bui2025trustmark,fernandez2024video}, but watermark recovery alone does not establish that visual observations still correspond to the accompanying robot actions. Embedding action information in visual observations provides evidence for checking this correspondence, whereas directly modifying actions may alter control semantics. We therefore carry action-related information through visual watermarks and compare recovered information with the accompanying actions during verification, checking vision--action binding while preserving robot actions.

We present \textbf{SafeTraj}, an offline vision--action binding verification framework that preserves robot actions. A vision--action binding associates an executed action chunk with its subsequent visual chunk in a trajectory. Before dataset release, SafeTraj records this association by embedding the action representation into the visual chunk. During verification, it checks agreement between the recovered representation and the representation of the accompanying action chunk. A localization module combines per-frame action consistency with visual context to identify frames whose recovered action information is inconsistent with the accompanying actions. Permutation-invariant pooling supports recovery of binding information from aligned surviving frames within a visual chunk. \textbf{The contributions are:}
\begin{itemize}
    \item \textbf{Vision--action binding verification.} We are the first to formulate vision--action binding verification for embodied data, checking agreement between action information embedded in visual observations and the accompanying actions while preserving robot actions during protection.
    \item \textbf{Causal watermarking and tamper localization.} We embed executed-action information into subsequent visual observations, compare the recovered information with the accompanying actions to detect binding disruptions, and localize mismatched visual frames.
    \item \textbf{Multi-task and cross-dataset evaluation.} We evaluate binding detection, visual tamper localization, and cross-dataset transfer on LIBERO and DROID, demonstrating the effectiveness of the method through baseline comparisons, module ablations, and image-quality experiments.
\end{itemize}
}

\section{Related Work}

{
\subsection{Embodied Data and Models}
Currently, trajectory data are commonly collected through real-robot teleoperation~\cite{zhao2023learning,walke2023bridgedata,fu2024mobile,khazatsky2024droid,open_x_embodiment_collaboration2024open} or generated in simulation with expert policies~\cite{liu2023libero,mandlekar2024mimicgen,nasiriany2024robocasa}, both of which require substantial human, hardware, or engineering effort~\cite{BlackK-RSS-25,lin2025constraintpreservingdatagenerationvisuomotor}. Representative resources such as Open X-Embodiment, LIBERO, and BridgeData V2 collect or aggregate embodied learning trajectories from different institutions, platforms, and environments across real and simulated settings~\cite{open_x_embodiment_collaboration2024open,liu2023libero,walke2023bridgedata}. During redistribution and reuse, trajectory videos may be transcoded, cropped, subsampled, or split into frames, separating metadata-based provenance from the content~\cite{gebru2021datasheetsdatasets}. Verifying the binding between visual observations and their accompanying actions is therefore an important open problem for the trustworthy use of embodied data.
}

{
\subsection{Data Poisoning Attacks}
Backdoor attacks cause models to behave normally on benign inputs but execute attacker-specified behavior when a trigger is present~\cite{li2022backdoor}. Since BadNets introduced the canonical trigger-based data-poisoning paradigm~\cite{gu2017badnets}, similar threats have been extended to robotic manipulation and embodied policies, including poisoned behavior-cloning demonstrations, compromised modular robotic policies, and trigger-induced control deviations in Vision-Language-Action models~\cite{kalra2025dataset,wang2024trojanrobot,zhou2026badvla}. Recent work further expands the attack surface by using robot states or model dynamics as triggers~\cite{guo2026state,an2026flowhijack}. Such attacks may remain hidden under clean evaluation while causing unsafe motions, failed grasps, or collisions once activated. { These threats highlight the need to check vision--action pairing consistency before using embodied data.}
}

{
\subsection{Deep Watermarking}
Digital watermarking has evolved from handcrafted spatial- and transform-domain schemes~\cite{van1994digital,wolfgang1996watermark,navas2008dwt,barni2001improved} to end-to-end neural frameworks~\cite{zhu2018hidden,luo2020distortion,tancik2020stegastamp,ma2022towards,bui2025trustmark}. In image watermarking, representative methods improve imperceptibility, robustness, tracing, and tamper localization through jointly trained encoder–decoder architectures, noise modeling, invertible designs, and blind extraction~\cite{zhu2018hidden,jia2021mbrs,ma2022towards,wu2023sepmark,bui2025trustmark,zhang2025omniguard}. Video watermarking further extends robustness to spatiotemporal transformations, codecs, diffusion-generated videos, and temporal tamper localization~\cite{zhang2019robust,luo2023dvmark,fernandez2024video,hu2025videoshield}. These methods primarily target watermark embedding and recovery, rather than pairing consistency between robot actions and visual observations. Existing visual watermarking methods can also be adapted for binding verification by converting robot actions into bit encodings and embedding them in video frames. In contrast to checking actions through bit matching, SafeTraj embeds learned continuous action representations in visual observations, preserves robot actions while maintaining visual fidelity, and further enables localization of mismatched visual segments.
}

\begin{figure}[hptb]

    \centering
    \includegraphics[width=\columnwidth]{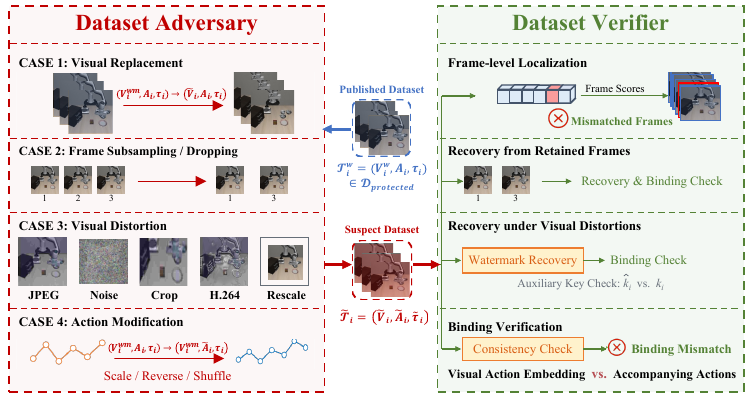}
    \caption{\textbf{Vision--action binding verification for embodied data.}}
    \label{fig:threat_model}
\end{figure}

{
\section{Threat Model}
\textbf{(1) Trusted publisher.} Before releasing embodied visual trajectory data, the publisher applies SafeTraj to embed executed-action representations and a random trajectory key into subsequent visual observations, preserving the original actions, states, timestamps, and trajectory structure. \textbf{(2) Black-box adversary.} The adversary can access published data but not model parameters or internal features. It can break vision--action correspondence by modifying or replacing actions while retaining observations, or by replacing visual frames or segments with content from other trajectories while retaining actions. Evaluation constructs visual mismatches using frames from other protected trajectories. \textbf{(3) Verifier.} The verifier receives the visual observations under inspection, accompanying actions, and registered key, pairs surviving frames with their corresponding action segments, and checks binding consistency.
}

\section{Method}
\label{sec:method}

\begin{figure*}[t]

\centering
\includegraphics[width=\textwidth]{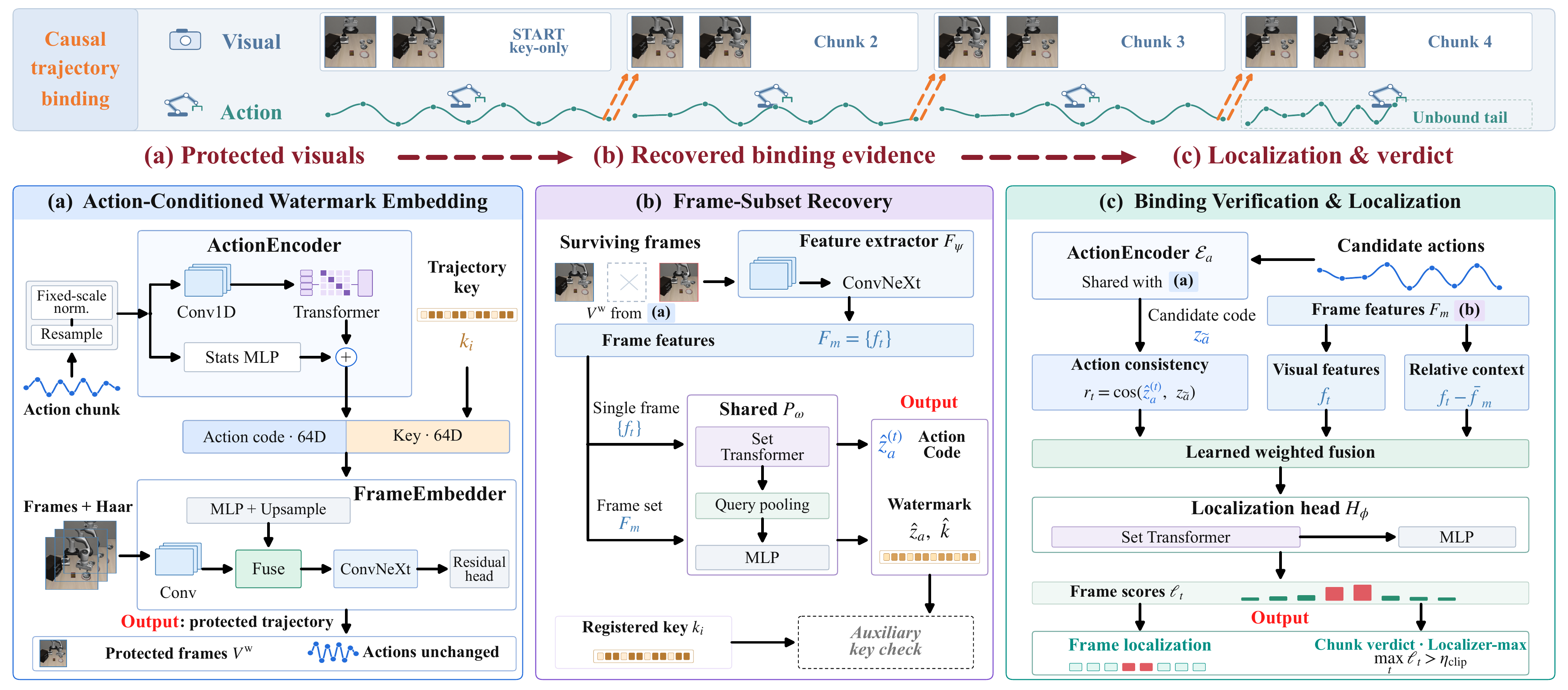}
\caption{\textbf{Framework of SafeTraj.}
Top: Causal trajectory binding links completed action chunks to subsequent visual
chunks (key-only start; unbound tail).
\textbf{(a)} Embeds action codes and keys into visuals, preserving actions.
\textbf{(b)} Recovers binding evidence from single frames or frame subsets, with
an auxiliary key check.
\textbf{(c)} Localizes frames with vision--action mismatches and determines
whether each visual chunk matches its paired action chunk.}
\label{fig:framework}
\end{figure*}

{
\paragraph{Overview.}
As shown in Figure~\ref{fig:framework}, SafeTraj protects an offline trajectory
$\mathcal{T}_i=(V_i,A_i,\tau_i)$, where
$V_i=\{v_{i,t}\}_{t=1}^{n_i}$ is the visual stream,
$A_i=\{a_{i,t}\}_{t=1}^{n_i}$ is the action stream, and $\tau_i$ contains
timestamps.  It produces
$\mathcal{T}_i^{\mathrm{w}}=(V_i^{\mathrm{w}},A_i,\tau_i)$ by modifying only
the visual observations; actions, states, timestamps, and demonstration
structure are unchanged.
}

\subsection{Action-Conditioned Watermark Embedding}

{
\paragraph{Action and watermark representation.}
The ActionEncoder first resamples an action sequence to $L$ steps and
normalizes each dimension by a fixed physical scale $s\in\mathbb{R}_{+}^{d}$:
\begin{equation}
\bar A_i=\operatorname{clip}\!\left(\mathcal{R}_{L}(A_i)\oslash s,-1,1\right).
\label{eq:action_normalization}
\end{equation}
Here $\mathcal{R}_{L}$ denotes linear temporal resampling. Fixed-scale
normalization retains absolute magnitude relative to the action scale.
The normalized sequence is encoded as
\begin{equation}
z_{a,i}:=\mathcal{E}_a(A_i)=\frac{E_a(\bar A_i)}{\|E_a(\bar A_i)\|_2}\in\mathbb{R}^{D}.
\label{eq:action_representation}
\end{equation}
Here $D$ is the shared dimensionality of the action code and trajectory key.
The encoder $E_a$ combines temporal convolution, a Transformer, and action
statistics to represent action order and magnitude changes. The action
representation is concatenated with a trajectory key to form the watermark:
\begin{equation}
w_i=\left[\sqrt{D}\,\operatorname{sg}(z_{a,i})\Vert k_i\right]\in\mathbb{R}^{2D}.
\label{eq:action_watermark}
\end{equation}
Here $k_i\in\{-1,+1\}^{D}$ is an independently sampled trajectory key
retained for an auxiliary comparison with the registered trajectory key, and $\operatorname{sg}$
denotes stop-gradient. The factor $\sqrt{D}$ matches the norms of the two components.

}

{
\paragraph{Causal trajectory binding.}
SafeTraj binds the preceding complete action chunk to the current visual
chunk. Their indices $H_{i,m}$ and $C_{i,m}$ satisfy
$\max H_{i,m}<\min C_{i,m}$ for $m>1$. The chunk-level action
representation is
\begin{equation}
z_{a,i,m}^{\mathrm{c}}=
\begin{cases}
z_{\mathrm{START}}, & m=1,\\
\mathcal{E}_a(A_i[H_{i,m}]), & m>1.
\end{cases}
\label{eq:causal_binding}
\end{equation}
The fixed placeholder $z_{\mathrm{START}}=0_D$ makes the first visual
chunk key-only. Each chunk's watermark is then
\begin{equation}
w_{i,m}=\left[\sqrt{D}\,\operatorname{sg}\!\left(z_{a,i,m}^{\mathrm{c}}\right)\Vert k_i\right].
\label{eq:chunk_watermark}
\end{equation}
Here $D$ denotes the shared dimensionality of the action code and trajectory key.
The same $k_i$ is shared across the trajectory. Binding verification covers
action chunks whose information is embedded in subsequent visual chunks;
terminal actions without a subsequent visual chunk remain unbound.

}

\paragraph{Visual embedding.}
For frame $v_{i,t}$ in chunk $m(t)$, FrameEmbedder $G_\theta$ predicts a
texture-conditioned residual:
\begin{equation}
\begin{aligned}
\delta_{i,t}
&=G_\theta\!\left(v_{i,t},w_{i,m(t)},q(v_{i,t})\right),\\
v_{i,t}^{\mathrm{w}}
&=Q_8\!\left(v_{i,t}+\delta_{i,t}\right).
\end{aligned}
\label{eq:visual_embedding}
\end{equation}
{ Here $q(\cdot)$ is a Haar texture map and $Q_8$
performs uint8 quantization--dequantization. $G_\theta$ fuses image and
watermark features to generate and refine a visual residual.}  The protected trajectories form
$\mathcal{D}_{\mathrm{protected}}
=\{(V_i^{\mathrm{w}},A_i,\tau_i)\}_{i=1}^{N}$; the paired keys
$\{(i,k_i)\}_{i=1}^{N}$ are retained by the verifier.

\subsection{Frame-Subset Recovery and Verification}

{
\paragraph{Permutation-invariant recovery.}
Recovery operates within one visual chunk. Let $\mathcal{A}$ be a
visual distortion and $S_{i,m}\subseteq C_{i,m}$ the surviving frame indices
of chunk $m$. The available observations are
\begin{equation}
\bar V_{i,m}=\Pi_{S_{i,m}}\!\left(\mathcal{A}(V_i^{\mathrm{w}})\right).
\label{eq:surviving_frames}
\end{equation}
The operator $\Pi_{S_{i,m}}$ selects the surviving frames. The
FrameFeatureExtractor $F_\psi$ encodes each available frame as
\begin{equation}
f_{i,t}=F_\psi(\bar v_{i,t})=[m_{i,t}\Vert c_{i,t}]\in\mathbb{R}^{2D+256}.
\label{eq:frame_features}
\end{equation}
The watermark branch $m_{i,t}$ retains watermark information, while the content
branch $c_{i,t}$ provides visual context. Stacking the frame features gives
$F_{i,m}\in\mathbb{R}^{|S_{i,m}|\times(2D+256)}$, from which $P_\omega$ recovers
the action representation and key:
\begin{equation}
(\hat z_{a,i,m},\hat k_{i,m})=P_\omega(F_{i,m}),\qquad\|\hat z_{a,i,m}\|_2=1.
\label{eq:subset_recovery}
\end{equation}
The pool $P_\omega$ uses a Set Transformer with query pooling and
no positional encoding. For any row permutation $\Pi_\pi$, it satisfies
\begin{equation}
P_\omega(\Pi_\pi F_{i,m})=P_\omega(F_{i,m}).
\label{eq:permutation_invariance}
\end{equation}
Frame-subset sampling trains recovery from different numbers of available
frames within the same visual chunk.

}

{
\paragraph{Binding verification with an auxiliary key check.}
For visual chunk $m>1$, the candidate unit is
$\widetilde{\mathcal{U}}_{i,m}
=(\widetilde V_i[C_{i,m}],\widetilde A_i[H_{i,m}])$.
The verifier recovers $(\hat z_{a,i,m},\hat k_{i,m})$ from its surviving
frames and encodes the corresponding preceding actions as
$z_{\widetilde a,i,m}=\mathcal{E}_a(\widetilde A_i[H_{i,m}])$.
The binding consistency score is
\begin{equation}
s_{\mathrm{VAC},i,m}=\cos(\hat z_{a,i,m},z_{\widetilde a,i,m}).
\label{eq:verification_scores}
\end{equation}
A low score indicates vision--action mismatch. Mean VAC averages this score
over the evaluated binding-valid chunks. The auxiliary key score is
\begin{equation}
s_{\mathrm{key},i,m}=\frac{\hat k_{i,m}^\top k_i}{D}.
\label{eq:auxiliary_key_score}
\end{equation}
This score compares the recovered key with the registered trajectory key.

}

{
\paragraph{Frame-level localization and verdict.}
Applying $P_\omega$ to a singleton frame feature gives
$\hat z_{a,i,m}^{(t)}$. With the chunk mean
$\bar f_{i,m}=|S_{i,m}|^{-1}\sum_{t\in S_{i,m}}f_{i,t}$,
SafeTraj forms the localization features as
\begin{equation}
\begin{aligned}
u_{i,t}&=W_f f_{i,t}+\gamma_rW_r(f_{i,t}-\bar f_{i,m})\\
&\quad+\gamma_cW_c\cos(\hat z_{a,i,m}^{(t)},z_{\widetilde a,i,m}).
\end{aligned}
\label{eq:localization_features}
\end{equation}
The terms represent visual features, relative context, and per-frame action
consistency; $W_f,W_r,W_c$ are learned projections and $\gamma_r,\gamma_c$
are learned weights. The localization head predicts
\begin{equation}
\ell_{i,t}=H_\phi(\{u_{i,s}:s\in S_{i,m}\})_t.
\label{eq:localization}
\end{equation}
The Set Transformer and frame-wise MLP in $H_\phi$ produce anomaly
probabilities $p_{i,t}=\sigma(\ell_{i,t})$; frames with
$\ell_{i,t}>\eta_{\mathrm{frame}}$ are flagged.
For a binding-valid visual chunk with surviving frames, Localizer-max uses
\begin{equation}
s_{\mathrm{loc},i,m}
=\max_{t\in S_{i,m}}\ell_{i,t}.
\label{eq:localizer_max}
\end{equation}
The resulting visual-chunk binding verdict is
\begin{equation}
\mathcal{V}_{i,m}=\mathbf{1}\!\left[s_{\mathrm{loc},i,m}>\eta_{\mathrm{clip}}\right].
\label{eq:verdict}
\end{equation}
Here $\mathbf{1}[\cdot]$ is the indicator function; values 1 and 0 denote binding-mismatch and binding-consistent verdicts, respectively.
}

\subsection{Learning Objectives}

{
SafeTraj uses four loss terms to preserve image quality, recover the embedded
information, learn action correspondence, and supervise frame localization.
For a training clip, the chunk index $m$ is omitted below. The visual fidelity
objective is
\begin{equation}
\mathcal{L}_{\mathrm{vis}}=\lambda_p\mathcal{L}_{\mathrm{MSE}}
+\lambda_h\mathcal{L}_{\mathrm{Haar}}+\lambda_y\mathcal{L}_{\mathrm{YUV}}.
\label{eq:component_losses}
\end{equation}
$\mathcal{L}_{\mathrm{Haar}}$ and $\mathcal{L}_{\mathrm{YUV}}$ denote
spatially weighted and channel-wise high-frequency residual losses,
respectively. Watermark recovery uses
\begin{equation}
\begin{aligned}
\mathcal{L}_{\mathrm{rec}}
&=\lambda_a\!\left(1-\cos(\hat z_{a,i},\operatorname{sg}(z_{a,i}))\right)
+\lambda_k\operatorname{MSE}(\hat k_i,k_i)\\
&\quad+\lambda_f\mathcal{L}_{\mathrm{frame}}+\lambda_0\mathcal{L}_{\mathrm{clean}}.
\end{aligned}
\label{eq:recovery_loss}
\end{equation}
$\mathcal{L}_{\mathrm{frame}}$ regresses per-frame watermark predictions to the target
watermark, and $\mathcal{L}_{\mathrm{clean}}$ suppresses key responses on
unwatermarked frames. Binding consistency is learned through
\begin{equation}
\mathcal{L}_{\mathrm{VAC}}=\mathcal{L}_{\mathrm{NCE}}^{\mathrm{sym}}+\lambda_n\mathcal{L}_{\mathrm{hard}}+\lambda_o\mathcal{L}_{\mathrm{ord}}.
\label{eq:binding_loss}
\end{equation}
$\mathcal{L}_{\mathrm{NCE}}^{\mathrm{sym}}$ contrasts action representations
recovered from visual observations with the corresponding action embeddings using
cross-trajectory negatives; $\mathcal{L}_{\mathrm{hard}}$ uses scaled,
reversed, and shuffled actions as hard negatives, and
$\mathcal{L}_{\mathrm{ord}}$ reconstructs ordered action sequences. The localization objective is
\begin{equation}
\mathcal{L}_{\mathrm{loc}}=\operatorname{BCE}(p_{i,t},y_{i,t}).
\label{eq:localization_loss}
\end{equation}
Here $y_{i,t}$ is the visual-replacement mask. The total
objective is
\begin{equation}
\mathcal{L}
=\lambda_{\mathrm{vis}}\mathcal{L}_{\mathrm{vis}}
+\lambda_{\mathrm{rec}}\mathcal{L}_{\mathrm{rec}}
+\lambda_{\mathrm{VAC}}\mathcal{L}_{\mathrm{VAC}}
+\lambda_{\mathrm{loc}}\mathcal{L}_{\mathrm{loc}}.
\label{eq:total_loss}
\end{equation}
}

\section{Experiments}


\subsection{{Experimental Setup}}

{
\noindent\textbf{Data and training.} SafeTraj is pretrained and fine-tuned on LIBERO-90~\cite{liu2023libero}, then evaluated on held-out LIBERO-10 tasks using 200 calibration and 300 test demonstrations; visual-quality comparisons with action-encoding baselines share this test set. Direct transfer to DROID~\cite{khazatsky2024droid} uses 1,000/1,000 calibration/test tasks for the main evaluation and 200/300 for the localization ablation, without calibration/test task overlap in either split. Visual-watermark comparisons use $128\times128$, eight-frame LIBERO-90 clips. We set $D=64$, yielding a 128-dimensional watermark.

\noindent\textbf{Baselines.} VideoSeal v1.0~\cite{fernandez2024video} with fixed weights embeds 128-bit unquantized or quantized action encodings, denoted Action enc. and Quant. enc. Direct and Localizer denote action cosine distance and localization-head scores; external visual-watermark methods use released weights and native configurations.

\noindent\textbf{Evaluation rules.} Frame-level comparisons use maximum-frame scores for clip decisions, with the localization-head maximum denoted Localizer-max; pooled comparisons use Mean VAC average consistency or baseline clip-decoding scores. Each method separately calibrates frame and clip thresholds on clean calibration data at 1\% target FAR, then fixes them during testing.

\noindent\textbf{Modification and degradation.} Visual replacement uses eight-frame causal chunks and same-key donors, drawn from the same task for LIBERO; same-action controls embed receiver actions, while different-action replacements embed donor actions. Action edits include scaling, temporal shifts, and individual offsets of 5\% of scale in the six non-gripper dimensions. Degradation evaluation covers frame loss and media processing; media-recovery curves use attack-specific models. \textit{Further experimental details are provided in the supplementary material.}
}

\subsection{{Vision--Action Binding Verification}}

{
This section evaluates binding verification under visual replacement and action modification, followed by cross-dataset detection and localization on DROID.
}

{
\paragraph{Visual-replacement detection and localization.}
Table~\ref{tab:frame_digest_comparison} compares visual-replacement detection and localization at 12.5\% replacement. The Localizer attains 100\% clip TPR at 1.67\% clean FAR and frame F1 of 0.9901. The systems differ in both watermarking-model training and action representation. Under matched frame-level decisions, all four methods attain 100\% frame-level and maximum-frame-score clip TPR at 12.5\%, 25\%, and 50\% replacement. Frame AP is also 1.0 up to numerical
precision. At 25\%/50\%, unquantized-encoding same-action clip alerts are
1.00\%/0.67\%, quantized-encoding alerts 3.00\%/2.00\%; direct and learned
SafeTraj alerts remain 0.67\% and 2.33\%, respectively.  The localization head achieves higher frame F1 under sparse replacement, with higher clip false-alarm rates on clean data and same-action controls.
}

\begin{table}[t]
\color{black}
\centering\fontsize{9pt}{11pt}\selectfont
\setlength{\tabcolsep}{2pt}
\begin{tabularx}{\linewidth}{@{}l*{4}{>{\raggedleft\arraybackslash}X}@{}}
\toprule
\textbf{{Method}} & \textbf{{TPR $\uparrow$}} & \textbf{{FAR $\downarrow$}} & \textbf{{Alert $\downarrow$}} & \textbf{{F1 $\uparrow$}} \\
\midrule
{Action enc.} & {100.0}\% & {0.67}\% & {0.33}\% & {0.9772} \\
{Quant. enc.} & {100.0}\% & {1.33}\% & {2.00}\% & {0.9709} \\
\rowcolor{blue!8}
{SafeTraj (Direct)} & {100.0}\% & {0.67}\% & {0.67}\% & {0.9772} \\
\rowcolor{blue!8}
{SafeTraj (Ours)} & {100.0}\% & {1.67}\% & {2.33}\% & {0.9901} \\
\bottomrule
\end{tabularx}
\caption{\textbf{Comparison of action-binding verification methods.} TPR denotes the clip-level detection rate for different-action replacements, FAR is the clean clip false-alarm rate, and Alert is the same-action control clip-alarm rate; all use maximum-frame scoring. F1 measures frame localization at a separately calibrated threshold.}
\label{tab:frame_digest_comparison}
\end{table}

\begin{figure}[t]

\centering
\includegraphics[width=\columnwidth]{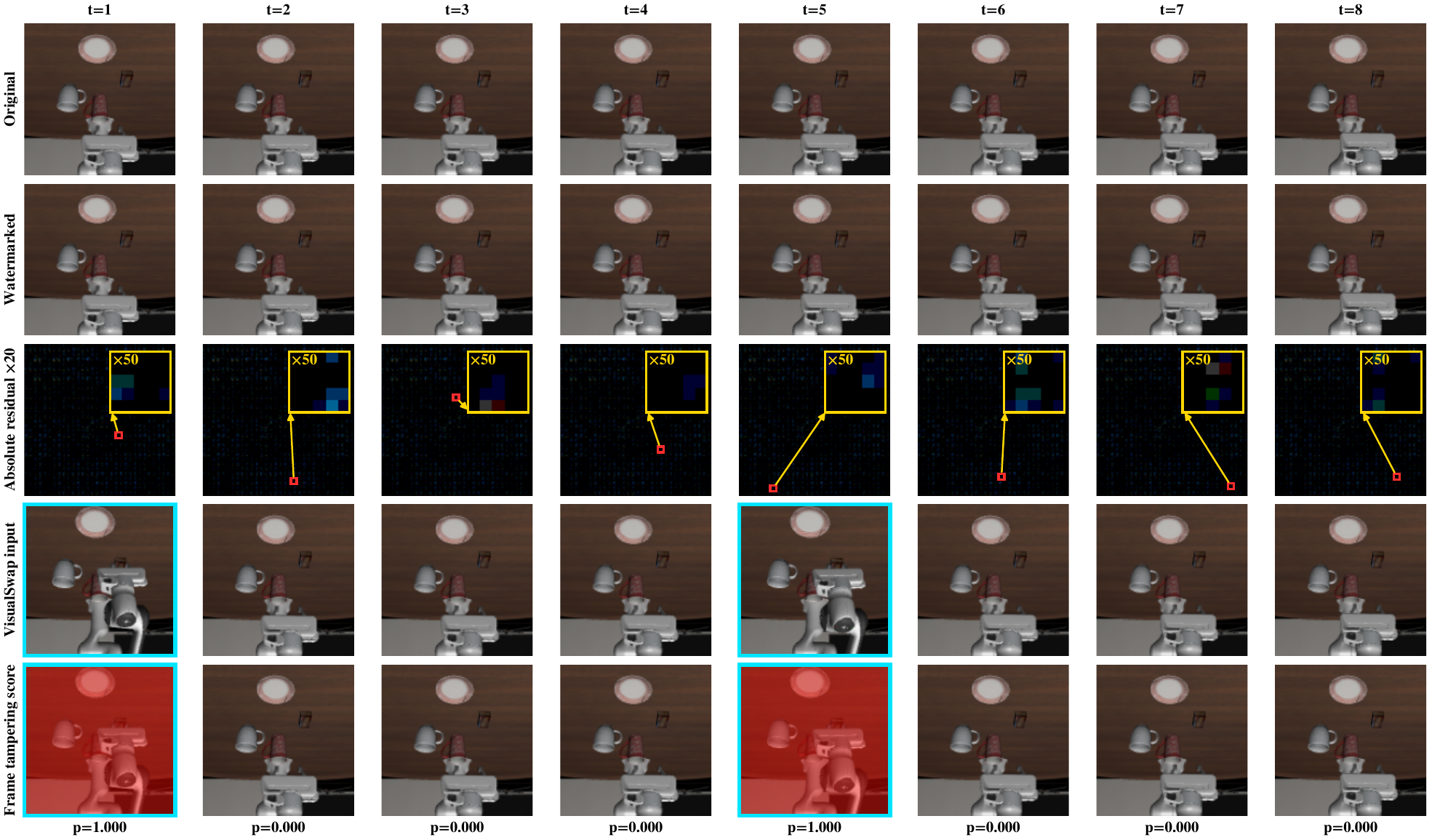}
\caption{\textbf{Visual fidelity and visual-replacement localization.}  The visualization
shows the original and watermarked frames, the $20{\times}$amplified residual,
the partially replaced VisualSwap input, and the predicted frame-level tampering
heatmap.}
\label{fig:qualitative}
\end{figure}

{
Table~\ref{tab:localization} reports SafeTraj's clip detection using Mean VAC and its frame-level localization, alongside the action-encoding baseline and same-action alerts. SafeTraj and Action Encoding each yield 0.67\% clean FAR. SafeTraj detects all replaced frames carrying mismatched action information while maintaining a clip-alarm rate close to the clean-data FAR for replacements with matching action information, effectively distinguishing matched from mismatched actions. The test frame FPR is 0.33\%, and the frame-alarm rate for same-action controls is below 2\%. Mean VAC detects 15.3\% of clips at 12.5\% replacement, showing that short mismatched segments can be diluted by trajectory aggregation. Figure~\ref{fig:qualitative} shows that watermarked frames remain visually consistent with the originals, while the localization module accurately identifies the replaced frames and assigns low anomaly scores to the remaining frames.
}

\begin{table}[t]
\color{black}
\centering
\fontsize{9pt}{11pt}\selectfont
\setlength{\tabcolsep}{4pt}
\begin{tabular*}{\linewidth}{@{\extracolsep{\fill}}ccccc@{}}
\toprule
\textbf{{Swap}} & \textbf{{Action enc.}} & \multicolumn{3}{c}{\textbf{{SafeTraj (Ours)}}} \\
\cmidrule(lr){3-5}
\textbf{{ratio}} & \textbf{{TPR $\uparrow$}} & \textbf{{TPR $\uparrow$}} & \textbf{{Alert $\downarrow$}} & \textbf{{AP $\uparrow$}} \\
\midrule
12.5\% & 0.030 & 0.153 \textcolor[RGB]{70,150,210}{(+0.123)} & 0.007 & 1.000 \\
25\% & 0.170 & 0.813 \textcolor[RGB]{70,150,210}{(+0.643)} & 0.007 & 1.000 \\
50\% & 0.983 & 0.993 \textcolor[RGB]{70,150,210}{(+0.010)} & 0.007 & 1.000 \\
\bottomrule
\end{tabular*}
\caption{\textbf{Binding verification and localization under visual replacement.} Evaluation uses same-key, same-task VisualSwap on LIBERO-10. TPR and AP use different-action payloads; Alert uses same-action controls. Parentheses show absolute TPR gains over Action enc.}
\label{tab:localization}
\end{table}

{
\paragraph{Action-modification detection.}
Table~\ref{tab:binding} shows that SafeTraj achieves detection rates of at least 99.7\% under action scaling, temporal shifts, and single-dimension offsets, reaching 100\% for scaling by 0.95 and single-dimension offsets. For a one-step delay, its TPR reaches 99.9\%, compared with 99.7\% for both action-encoding baselines. These results demonstrate effective detection of changes in action magnitude and temporal correspondence.
}

\begin{table}[t]
\color{black}
\centering
\fontsize{9pt}{11pt}\selectfont
\setlength{\tabcolsep}{1pt}
\begin{tabular*}{\linewidth}{@{\extracolsep{\fill}}lccc@{}}
\toprule
\begin{tabular}[c]{@{}c@{}}\textbf{Action}\\\textbf{edit}\end{tabular} &
\begin{tabular}[c]{@{}c@{}}\textbf{VideoSeal +}\\\textbf{{Action enc.}}\end{tabular} &
\begin{tabular}[c]{@{}c@{}}\textbf{VideoSeal +}\\\textbf{{quant. enc.}}\end{tabular} & \begin{tabular}[c]{@{}c@{}}\textbf{SafeTraj}\\\textbf{(Ours)}\end{tabular} \\
\midrule
Scale $\times0.95$ & {1.000} & {1.000} & {1.000} \\
Scale $\times1.05$ & {1.000} & {0.993} & {0.998} \\
{Shift $-1$} & {0.997} & {0.997} & {0.997} \\
{Shift $+1$} & {0.997} & {0.997} & {0.999} \\
{1D offset} & {1.000} & {1.000} & {1.000} \\
\bottomrule
\end{tabular*}
\caption{\textbf{Action-mismatch detection.} All three methods report TPR $\uparrow$ on LIBERO-10 at 1\% target calibration FAR. The action-encoding baselines adapt VideoSeal~\cite{fernandez2024video}.}
\label{tab:binding}
\end{table}

{
\paragraph{Cross-dataset detection and localization.}
Table~\ref{tab:droid_confirmation} compares Mean VAC and Localizer-max on DROID~\cite{khazatsky2024droid}. At 12.5\% replacement, the localization module achieves 99.1\% TPR, compared with 6.5\% for Mean VAC. Averaging dilutes localized mismatch signals by combining anomalous and normal frames, whereas per-frame localization scores and maximum aggregation highlight anomalous frames and improve detection of short mismatched segments. Across replacement ratios from 12.5\% to 50\%, the localization module maintains 99.1\% TPR and frame AP of at least 0.9989, demonstrating accurate detection and localization on the new dataset. Alongside this detection performance, the clean FAR is 1.3\%, and same-action control clip-alarm rates are 2.5--3.3\%.
}

\begin{table}[t]
\color{black}
\centering
\fontsize{9pt}{11pt}\selectfont
\setlength{\tabcolsep}{2pt}
\begin{tabular*}{\linewidth}{@{\extracolsep{\fill}}ccccc@{}}
\toprule
\textbf{{Swap ratio}} & \textbf{{VAC TPR $\uparrow$}} & \textbf{{Loc. TPR $\uparrow$}} & \textbf{{Alert $\downarrow$}} & \textbf{{AP $\uparrow$}} \\
\midrule
12.5\% & 0.065 & 0.991 & 0.025 & 0.9989 \\
25\% & 0.345 & 0.991 & 0.028 & 0.9996 \\
50\% & 0.904 & 0.991 & 0.033 & 0.9998 \\
\bottomrule
\end{tabular*}
\caption{\textbf{Cross-dataset binding detection and localization.} Same-key VisualSwap on DROID; VAC TPR / Loc. TPR use mean consistency / maximum localization scores. Alert measures same-action clip alarms; AP measures frame localization.}
\label{tab:droid_confirmation}
\end{table}

\begin{table*}[tp]
\color{black}
\centering
{\fontsize{9pt}{11pt}\selectfont
\setlength{\tabcolsep}{2pt}
{\setlength{\tabcolsep}{0.5pt}
\begin{tabularx}{\textwidth}{@{}ccc*{4}{>{\centering\arraybackslash}X}c@{}}
\toprule
\textbf{\mbox{Method}} & \textbf{\mbox{Native carrier}} & \textbf{\mbox{Watermark length}} &
\textbf{\mbox{PSNR $\uparrow$}} & \textbf{\mbox{SSIM $\uparrow$}} &
\textbf{\mbox{LPIPS $\downarrow$}} & \textbf{\mbox{tLP $\downarrow$}} &
\textbf{\mbox{Clean Bit Acc. $\uparrow$}} \\
\midrule
HiDDeN$^\dagger$~\cite{zhu2018hidden} & Single image & 48-bit & 33.04 & 0.8419 & 0.0568 & 0.0014 & 0.7921 \\
MBRS~\cite{jia2021mbrs} & Single image & 30-bit & 33.99 & 0.8424 & 0.0325 & 0.0008 & 1.0000 \\
CIN~\cite{ma2022towards} & Single image & 30-bit & 42.88 & 0.9746 & 0.0013 & 0.0002 & 1.0000 \\
SepMark~\cite{wu2023sepmark} & Single image & 30-bit & 36.00 & 0.951 & 0.0243 & 0.0007 & 0.9704 \\
TrustMark-Q~\cite{bui2025trustmark} & Frame-wise & 100-bit & 44.89 & 0.9855 & 0.0009 & 0.0002 & 1.0000 \\
VideoSeal v1.0~\cite{fernandez2024video} & Video & 256-bit & 51.19 & 0.9982 & 0.0007 & 0.0002 & 0.894 \\
\rowcolor{blue!8}
SafeTraj (Ours) & Vision-action &
\mbox{64-bit key + 64-d action} & 53.22 & 0.9978 &
$1.32\mathrm{e}{-5}$ & $1.54\mathrm{e}{-5}$ & 1.0000 \\
\bottomrule
\end{tabularx}
}
\par\vspace{2pt}
{\renewcommand{\tabularxcolumn}[1]{m{#1}}
\begin{tabularx}{\textwidth}{
>{\hsize=1.30\hsize\centering\arraybackslash}X
>{\hsize=0.95\hsize\centering\arraybackslash}X
>{\hsize=0.95\hsize\centering\arraybackslash}X
>{\hsize=0.95\hsize\centering\arraybackslash}X
>{\hsize=0.95\hsize\centering\arraybackslash}X
>{\hsize=0.95\hsize\centering\arraybackslash}X
>{\hsize=0.95\hsize\centering\arraybackslash}X}
\toprule
& \multicolumn{6}{c}{\textbf{Bit accuracy $\uparrow$}} \\
\cmidrule(lr){2-7}
\textbf{Method} &
\begin{tabular}[c]{@{}c@{}}\strut\textbf{Gaussian}\\\strut\textbf{\boldmath $\sigma{=}0.02$}\end{tabular} &
\begin{tabular}[c]{@{}c@{}}\strut\textbf{Rescale}\\\strut\textbf{\boldmath $r{=}0.5$}\end{tabular} &
\begin{tabular}[c]{@{}c@{}}\strut\textbf{Crop 70\%}\\\strut\textbf{\boldmath area}\end{tabular} &
\begin{tabular}[c]{@{}c@{}}\strut\textbf{Real JPEG}\\\strut\textbf{\boldmath QF=50}\end{tabular} &
\begin{tabular}[c]{@{}c@{}}\strut\textbf{Real H.264}\\\strut\textbf{\boldmath CRF=23}\end{tabular} &
\begin{tabular}[c]{@{}c@{}}\strut\textbf{Frame drop}\\\strut\textbf{\boldmath 50\%}\end{tabular} \\
\midrule
HiDDeN$^\dagger$~\cite{zhu2018hidden} & 0.7918 & 0.6235 & 0.6852 & 0.5775 & 0.655 & 0.7915 \\
MBRS~\cite{jia2021mbrs} & 1.0000 & 1.0000 & 0.5042 & 0.9997 & 0.9997 & 1.0000 \\
CIN~\cite{ma2022towards} & 1.0000 & 0.9998 & 0.5008 & 0.9828 & 0.7606 & 1.0000 \\
SepMark~\cite{wu2023sepmark} & 0.9958 & 0.9196 & 0.5041 & 0.9533 & 0.8224 & 0.9701 \\
TrustMark-Q~\cite{bui2025trustmark} & 0.9994 & 0.9906 & 0.9996 & 0.8424 & 0.7028 & 0.9999 \\
\mbox{VideoSeal v1.0~\cite{fernandez2024video}} & 0.8008 & 0.7241 & 0.6659 & 0.5055 & 0.5559 & 0.8935 \\
\rowcolor{blue!8}
\mbox{SafeTraj (Ours)} & 1.0000 & 1.0000 & 0.6879 & 0.7460 & 0.9535 & 1.0000 \\
\bottomrule
\end{tabularx}
}
\par\vspace{2pt}
\begin{tabularx}{\textwidth}{
>{\hsize=0.80\hsize\centering\arraybackslash}X
>{\hsize=0.90\hsize\centering\arraybackslash}X
>{\hsize=1.05\hsize\centering\arraybackslash}X
>{\hsize=1.25\hsize\centering\arraybackslash}X}
\toprule
\textbf{\mbox{Method}} & \textbf{\mbox{Action Cosine $\uparrow$}} &
\textbf{\mbox{Source ROC-AUC $\uparrow$}} &
\textbf{\mbox{Source TPR @ FPR=1\% $\uparrow$}} \\
\midrule
\rowcolor{blue!8}
\mbox{SafeTraj (Ours)} & 0.9942 & 1.0000 & 1.0000 \\
\bottomrule
\end{tabularx}
}
\caption{\textbf{Comparison of visual fidelity and watermark information recovery.} The three panels report clean visual quality and watermark recovery, bit accuracy after specified attacks, and SafeTraj action-representation recovery and comparison of recovered keys with registered trajectory keys.}
\label{tab:visual_watermark_baselines}
\end{table*}

\subsection{{Visual Frame Quality and Degradation Effects}}

{
This section first compares watermarked frame quality and checks the preservation of actions and other data, then evaluates how frame loss and media processing affect binding detection and watermark recovery.
}

{
\paragraph{Visual-watermark comparison.}
Table~\ref{tab:visual_watermark_baselines} compares visual quality and recovery for SafeTraj and six visual-watermarking methods. SafeTraj achieves 53.22\,dB PSNR, LPIPS of $1.32{\times}10^{-5}$, and tLP of $1.54{\times}10^{-5}$, while recovering its 64-bit key with 100\% bit accuracy. VideoSeal~\cite{fernandez2024video} obtains SSIM of 0.9982 versus SafeTraj's 0.9978. Under the specified attack conditions, SafeTraj retains 100\% bit accuracy for Gaussian noise, rescaling, and 50\% frame dropping, and reaches 0.9535 for real H.264, 0.6879 for cropping, and 0.7460 for JPEG. Action-recovery cosine is 0.9942; auxiliary source ROC-AUC and TPR at 1\% FPR both reach 1.0000.
}

{
\paragraph{Visual fidelity and data preservation.}
Table~\ref{tab:heldout_visual_quality} compares visual quality under action binding. SafeTraj obtains
higher PSNR and lower LPIPS than the VideoSeal~\cite{fernandez2024video} baseline adapted to embed action encodings, with
slightly lower SSIM. These results quantify the observation changes needed
to embed binding information in the visual stream. Paired data checks confirm that the inspected actions and other nonvisual fields remain unchanged. In Figure~\ref{fig:qualitative}, the watermarked frames preserve robot and scene details from the originals, and the amplified residuals show that watermark embedding introduces small pixel changes.
}

\begin{table}[t]
\color{black}
\centering
\fontsize{9pt}{11pt}\selectfont
\setlength{\tabcolsep}{0.5pt}
\medmuskip=0mu
\begin{tabularx}{\linewidth}{@{}lc>{\centering\arraybackslash}Xc@{}}
\toprule
\textbf{{Method}} & \textbf{{PSNR $\uparrow$}} & \textbf{{SSIM $\uparrow$}} & \textbf{\mbox{LPIPS $(\times10^{-4})$ $\downarrow$}} \\
\midrule
{Action enc.} & $50.46\pm0.50$ & $0.997\pm3\mathrm{e}{-4}$ &
$8.47\pm4.16$ \\
\rowcolor{blue!8}
SafeTraj (Ours) & $53.09\pm0.52$ & $0.997\pm3\mathrm{e}{-4}$ &
$0.33\pm0.09$ \\
\bottomrule
\end{tabularx}
\caption{\textbf{Image fidelity comparison of visual watermarks.} Values are mean $\pm$ standard deviation.}
\label{tab:heldout_visual_quality}
\end{table}

{
\paragraph{Binding detection under frame loss.}
Table~\ref{tab:frame_subset} compares binding detection rates across retained-frame counts. With 4/8 frames retained, the localization module achieves TPRs of 51.3\%, 78.5\%, and 98.1\% at 12.5\%, 25\%, and 50\% replacement, respectively, demonstrating that SafeTraj can detect binding mismatches with half of the video frames missing. For a fixed retained-frame count, higher replacement ratios yield higher detection rates: more replaced frames allow more anomalous evidence to survive subsampling, supporting detection of vision--action mismatches by the localization module.
}

\begin{table}[t]
\color{black}
\centering
\fontsize{9pt}{11pt}\selectfont
\setlength{\tabcolsep}{2pt}
\begin{tabular*}{\linewidth}{@{\extracolsep{\fill}}cccc@{}}
\toprule
\shortstack[c]{\textbf{{Retained}}\\\textbf{{frames}}} & \shortstack[c]{\textbf{{12.5\%}}\\\textbf{{swap}}} & \shortstack[c]{\textbf{{25\%}}\\\textbf{{swap}}} & \shortstack[c]{\textbf{{50\%}}\\\textbf{{swap}}} \\
\midrule
8/8 & {0.153} / {\textcolor[RGB]{70,150,210}{1.000}} & {0.813} / {\textcolor[RGB]{70,150,210}{1.000}} & {0.993} / {\textcolor[RGB]{70,150,210}{1.000}} \\
6/8 & {0.302} / {\textcolor[RGB]{70,150,210}{0.754}} & {0.684} / {\textcolor[RGB]{70,150,210}{0.957}} & {0.991} / {\textcolor[RGB]{70,150,210}{1.000}} \\
4/8 & {0.417} / {\textcolor[RGB]{70,150,210}{0.513}} & {0.673} / {\textcolor[RGB]{70,150,210}{0.785}} & {0.939} / {\textcolor[RGB]{70,150,210}{0.981}} \\
2/8 & {0.260} / {\textcolor[RGB]{70,150,210}{0.268}} & {0.429} / {\textcolor[RGB]{70,150,210}{0.431}} & {\textcolor[RGB]{70,150,210}{0.793}} / {0.759} \\
1/8 & {\textcolor[RGB]{70,150,210}{0.129}} / {0.112} & {\textcolor[RGB]{70,150,210}{0.249}} / {0.208} & {\textcolor[RGB]{70,150,210}{0.515}} / {0.423} \\
\bottomrule
\end{tabular*}
\caption{\textbf{Binding detection under video frame loss.} Cells report Clip TPR $\uparrow$ for Mean VAC (SafeTraj baseline) / Localizer-max (SafeTraj).}
\label{tab:frame_subset}
\end{table}

\begin{figure}[t]

\centering
\includegraphics[width=\columnwidth]{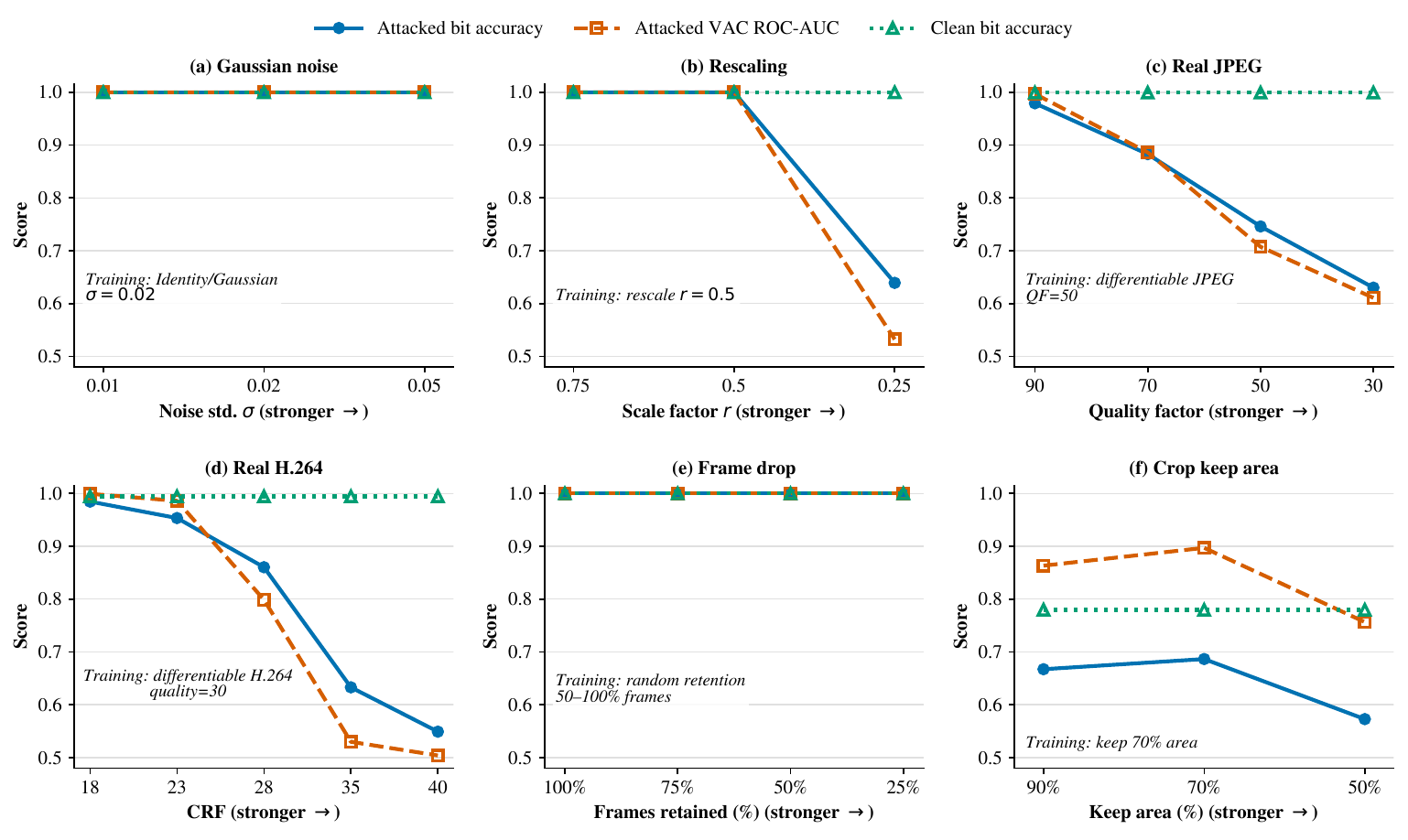}
\caption{\textbf{Vision--action binding performance under noise attacks.}  The panels report bit accuracy after processing and VAC ROC-AUC for Gaussian noise, rescaling, real JPEG, real
H.264, retained-frame ratio, and retained crop area.  The Crop panel additionally shows
clean recovery for context. { Each curve uses its specified attack-specific checkpoint; bit accuracy measures key recovery, and VAC ROC-AUC measures action consistency.}}
\label{fig:robustness_curves}
\end{figure}

{
\paragraph{Recovery after media processing.}
Figure~\ref{fig:robustness_curves} shows watermark recovery and action-consistency discrimination across media-processing strengths, while Table~\ref{tab:visual_watermark_baselines} reports results at specified operating points. Both metrics remain near 1.0 under Gaussian noise and frame dropping; real H.264 at CRF=23 retains a bit accuracy of 0.9535 and a VAC ROC-AUC of 0.9861. Both metrics decrease as JPEG and H.264 compression becomes stronger, showing that compression strength affects watermark recovery quality and action-consistency discrimination.
}

\subsection{{Ablation Studies}}

\begin{figure}[htpb]
    \centering
    \includegraphics[width=\columnwidth]
    {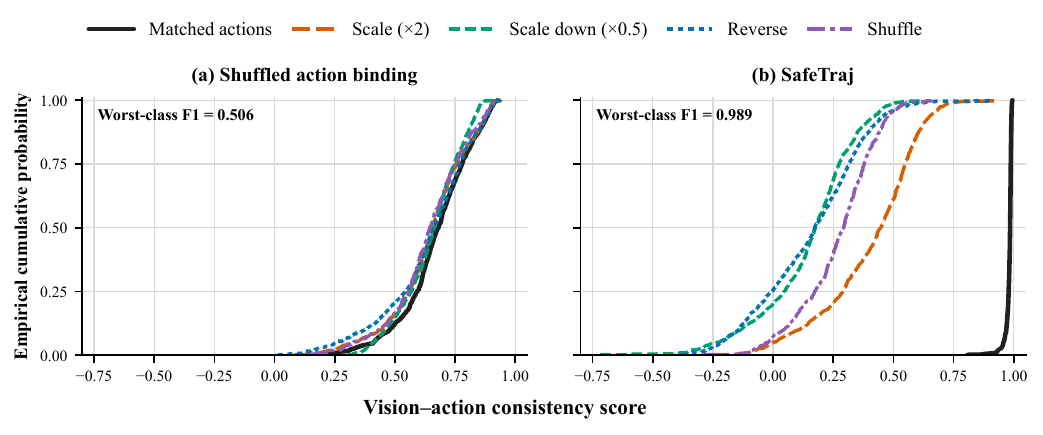}
    \caption{{\textbf{Effect of action binding on vision--action mismatch detection.}} {(a) Shuffling action binding produces substantially overlapping scores for matched and tampered actions. (b) SafeTraj separates the distributions to distinguish matched from tampered actions.}}
    \label{fig:action_binding_ablation}
\end{figure}

{
\paragraph{Effect of action binding.}
As shown in Fig.~\ref{fig:action_binding_ablation},
shuffling action binding reduced the minimum VAC F1 across four action modifications---magnitude scaling up, magnitude scaling down, temporal reversal, and sequence shuffling---from 0.9891 to 0.5060 and action cosine
from 0.9805 to 0.6735, while key accuracy remained 1.0 in both models. { The results show that matched action conditioning provides critical and effective information for vision--action binding verification.}
}

{
\paragraph{Effect of localization context.}
Direct scoring detects 288 of 300 modified frames, giving 96.00\% TPR; the context head detects 299, giving 99.67\% TPR. Relative to direct scoring, the context head improves frame F1 and temporal IoU by 2.95\% and 3.96\%, respectively. Frame-level false-alarm rates on clean test data and same-action controls both increase by 100\%, reaching 0.67\%. Compared with SafeTraj's context localization head, the VideoSeal~\cite{fernandez2024video} baseline adapted to embed action encodings detects 298 modified frames, giving 99.33\% TPR, while SafeTraj's context localization head detects 299. Both methods achieve 99.33\% maximum-score clip TPR at 1.00\% clean clip FAR. Compared with the VideoSeal baseline adapted to embed action encodings, SafeTraj's context localization head improves frame F1 by 3.35\% and reduces false alarms on unmodified frames in attacked clips by 95\%, demonstrating more precise localization of visual mismatches.
}

{
\paragraph{Frame-set aggregation.}
This ablation compares recovery performance between the frame-set aggregation module and mean pooling. With the complete eight-frame input, their action cosine similarities are 0.9882 and 0.9921, respectively, with joint recovery losses of 0.1494 and 0.1420. Both methods retain 100\% key-bit accuracy with only one frame, supporting key recovery from incomplete visual chunks. Compared with mean pooling, the frame-set aggregation module reduces source MSE by 10.78\%, improving the precision of recovered key representations while maintaining key-decoding accuracy.
}

\FloatBarrier

{
\section{Conclusion}
We propose SafeTraj, a framework for vision--action binding verification in embodied trajectories that preserves robot actions. It embeds executed-action representations into subsequent video frames, compares recovered representations with those of accompanying actions, and combines per-frame consistency with visual context to localize frames carrying mismatched action information. Experiments on LIBERO and DROID demonstrate binding detection and localization across tasks and datasets. Compared with the action-encoding adaptation baseline, SafeTraj increases watermarked-frame PSNR and reduces LPIPS, while its localization module improves frame F1 and reduces false alarms on unmodified frames.
}

{\small
\bibliographystyle{ieeenat_fullname}
\bibliography{references}
}

\clearpage
\appendix
\raggedbottom
\setlength{\textfloatsep}{12pt plus 2pt minus 2pt}
\setlength{\floatsep}{8pt plus 2pt minus 2pt}
\setcounter{secnumdepth}{3}
\setcounter{section}{0}
\setcounter{subsection}{0}
\setcounter{table}{0}
\setcounter{figure}{0}
\setcounter{algorithm}{0}
\renewcommand{\thesubsection}{S\arabic{subsection}}
\renewcommand{\thesubsubsection}{\thesubsection.\arabic{subsubsection}}
\renewcommand{\thetable}{S\arabic{table}}
\renewcommand{\thefigure}{S\arabic{figure}}
\renewcommand{\thealgorithm}{S\arabic{algorithm}}
\renewcommand{\theHsubsection}{S\arabic{subsection}}
\renewcommand{\theHsubsubsection}{S\arabic{subsection}.\arabic{subsubsection}}
\renewcommand{\theHtable}{S\arabic{table}}
\renewcommand{\theHfigure}{S\arabic{figure}}
\renewcommand{\theHalgorithm}{S\arabic{algorithm}}
\maketitlesupplementary
{
\medskip
\noindent\textbf{Supplementary Overview}\par\smallskip
\noindent This supplementary material describes datasets, implementation details, and baseline evaluation methods, and provides supplementary results on binding detection, visual-replacement localization, frame-subset recovery, and downstream policy evaluation. {It also reports detection and localization across calibrated false-alarm targets, estimates action coverage under the publication rule and frame loss, and measures inference cost for publication and verification.}
}

\par\medskip

{

\begin{center}
\small
\renewcommand{\tabularxcolumn}[1]{m{#1}}
\begin{tabularx}{\columnwidth}{@{}lX@{}}
\toprule
\textbf{Main paper} & \textbf{Evaluation protocol} \\
\midrule
\raisebox{-.5\height}{\shortstack[l]{Abstract \\ Table 1}} & LIBERO-10, 12.5\% swap. Localizer-max detects 300/300 different-action clips and flags 5/300 clean and 7/300 same-action clips. Frame F1 is 0.9901 at a separately calibrated frame threshold. \\
\hdashline
Table 2 & Mean VAC scores binding-valid clips. Frame false positives count unreplaced frames within different-action clips. \\
\hdashline
\raisebox{-.5\height}{\shortstack[l]{Table 4 \\ Sec. 5.4}} & LIBERO-trained weights. DROID uses 1,000/1,000 calibration/test tasks for the main study and 200/300 for the localization ablation. \\
\hdashline
Tables 5--6 & PSNR is 53.22 dB on LIBERO-90 for the visual-watermark comparison and 53.09 dB on LIBERO-10 for the action-binding comparison. \\
\hdashline
Fig. 5 & Each media curve uses the corresponding distortion-trained checkpoint. \\
\bottomrule
\end{tabularx}
\captionof{table}{\textbf{Evaluation protocols for the main results.}}
\label{tab:supp-overview}
\end{center}
\subsection{LIBERO-10 Binding Evaluation}
\label{app:current_holdout}
}

{
SafeTraj undergoes visual-replacement pretraining and fine-tuning on LIBERO-90. The binding evaluation uses 500 demonstrations from ten LIBERO-10 tasks held out from training, stratified by task into 200 calibration and 300 test demonstrations. Action-edit and visual-replacement experiments share this split. Clip and frame thresholds are separately determined on clean calibration data at a target false-alarm rate of 1\% and remain fixed during testing. Mean VAC averages consistency over binding-valid chunks and uses a separately calibrated lower threshold.
}

{
\paragraph{Action-encoding baseline.}
The VideoSeal checkpoint is the released 256-bit image model, evaluated
without LIBERO retraining. Its payload is split into a 128-bit receiver key and
a 128-bit action HMAC. The unquantized encoding is HMAC over the float32
little-endian action tensor and its shape, truncated to 128 bits. The quantized
variant first divides by the fixed LIBERO action scale, clips to $[-1,1]$,
rounds to a $1/32$ grid, and then computes the encoding. Both baselines score the Hamming distance between the recovered action encoding and the encoding of the accompanying actions. Each baseline uses its own threshold calibrated
on clean demonstrations at the 1\% target FAR. For the maximum-frame
VisualSwap decision, the two baselines alert on 2 and 4 of 300 clean test
clips. The respective false-alarm rates are 0.67\% and 1.33\%.
}

{
\paragraph{Same-key VisualSwap.}
Receiver and donor demonstrations are from the same LIBERO task and use the
same receiver key. In the same-action control, donor frames carry the receiver
action payload; in the different-action condition, they carry the donor action
payload while the receiver action sequence remains unchanged. Replacements are
contiguous and use ratios 12.5\%, 25\%, and 50\%. Methods share receiver/donor pairs, keys, and replacement masks. At the frozen calibrated
frame threshold, all different-action replaced frames are detected (300,
600, or 1,200 frames per ratio). The frame FPR in the main paper is measured on unreplaced frames within different-action clips. The counts are 7/2,100, 6/1,800, and 4/1,200 across the three swap ratios, each giving 0.33\%. The separate all-clean frame count is given in Sec.~\ref{app:frame_encoding}. In the same-action control, 1.7--1.8\% of replaced frames
raise an alert. Mean VAC alerts on 2 of 300 same-action clips, the same count
as on the 300 clean clips. These VAC control rates are for the same-key VisualSwap protocol. The main paper reports the frame-level comparison with maximum-score clip decisions separately.
}

{
\paragraph{Coverage and action-edit boundary.}
A 16-step trajectory with eight-frame causal chunks contains one valid bound action interval of two, giving
50\% action coverage. { The verifier treats START as key-only.} Scaling the unbound terminal actions by one half leaves verification scores unchanged. { The verifier reports insufficient evidence when no video frames carrying the corresponding action information are available.}
}

{
\paragraph{Visual modification audit.}
{ On the visual-quality holdout containing 300 demonstrations,} SafeTraj obtains PSNR
$53.087\pm0.521$ dB, SSIM $0.9976\pm0.0003$, and LPIPS
$(3.31\pm0.90)\times10^{-5}$. For space, main Table~6 truncates the SSIM mean to three decimal places. The paired HDF5 audit found pixel changes in \texttt{obs/agentview\_rgb}. The actions matched bit for bit, and all 11 audited nonvisual fields matched. 
}

{
\subsection{Task-Disjoint DROID Confirmation}
\label{app:droid_confirmation}
}

{
SafeTraj is evaluated directly on DROID after LIBERO training, using 1,000 calibration and 1,000 test tasks with no task overlap. Receiver and donor trajectories come from the same task, and the localization module uses the maximum frame anomaly score for clip decisions. SafeTraj produces 13 false alerts among 1,000 clean test episodes, giving a 1.3\% false-alarm rate.
}

{
SafeTraj uses DROID's six Cartesian velocities and one gripper velocity as the normalized inputs to the action encoder. {We evaluate the LIBERO-trained model on DROID and calibrate the thresholds on clean DROID tasks.}
}

{

\subsection{Video-Frame Subset Analysis}
\label{app:frame_subset}
}

{
SafeTraj's frame-subset evaluation uses the 200 calibration and 300 test demonstrations from LIBERO-10, uniformly sampling 8, 6, 4, 2, or 1 frames within each causal eight-frame chunk with five masks per retained-frame count. SafeTraj's clip detection rates are computed using mean VAC and the maximum frame anomaly score and averaged over the five masks. Detection rates are computed over all test clips, including those with no replaced frames remaining after subsampling.
}

\subsection{Additional Evaluation with Frozen SafeTraj Models}
\label{app:v1_followups}

\begin{figure*}[t]
\centering
\includegraphics[width=\textwidth]{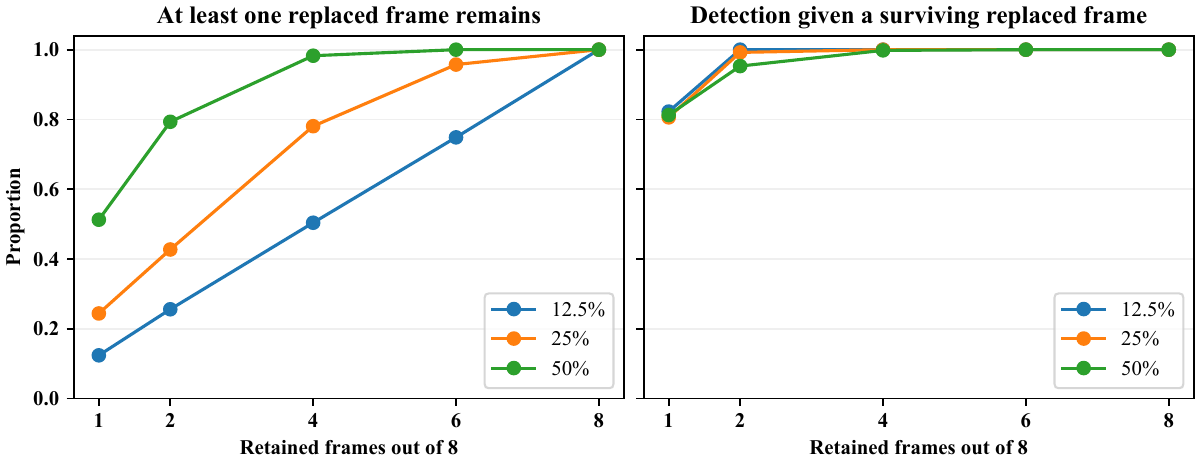}
\caption{\textbf{Frame subsampling measures tamper detection under increasing frame loss.} Left: fraction of trials with at least one replaced frame still visible. Right: fraction detected by Localizer-max among those trials. Color denotes the fraction of frames replaced before subsampling.}
\label{fig:v1_surviving_evidence}
\end{figure*}

\paragraph{Detection with surviving replacement evidence.}
We reuse the original masks and retention-specific clean calibration.
At four retained frames, Localizer-max flags 22/1500 clean trials.
Counts pool five masks over the same 300 demonstrations. Figure~\ref{fig:v1_surviving_evidence} shows that at 12.5\% replacement, fewer masks preserve evidence as more frames are dropped, while detection remains higher when a replaced frame survives.

\paragraph{Same-donor controls with nearby actions.}
For each of the 300 LIBERO-10 test receivers, we select the nearest eligible
same-task donor by RMS distance between the preceding action chunks, expressed
in fixed controller-scale units. We use a minimum RMS distance of 0.05 and
obtain a median distance of 0.135. The donor frames, receiver key, and replacement
mask are shared between conditions. The donor frames carry either the
receiver's actions or the donor's actions. Thresholds are set using
200 clean calibration demonstrations at a target FAR of 1\%.
\begin{table*}[!t]
\centering\small
\setlength{\tabcolsep}{3pt}
\begin{tabularx}{\textwidth}{ll*{4}{>{\centering\arraybackslash}X}}
\toprule
\multirow{2}{*}{\textbf{Layout}} & \multirow{2}{*}{\textbf{Swap}} & \multicolumn{2}{c}{\textbf{Mean VAC (clip)}} & \multicolumn{2}{c}{\textbf{Localizer (frame)}} \\
\cmidrule(lr){3-4}\cmidrule(lr){5-6}
 & & Different-action TPR $\uparrow$ & Same alert $\downarrow$ & Different-action TPR $\uparrow$ & Same alert $\downarrow$ \\
\midrule
Contiguous & 12.5\% & 7.00 & 0.67 & 99.00 & 2.00 \\
 & 25\% & 54.33 & 0.67 & 99.00 & 2.33 \\
 & 50\% & 95.33 & 0.67 & 97.33 & 1.83 \\
\hdashline
Random & 12.5\% & 7.00 & 0.67 & 99.00 & 2.33 \\
 & 25\% & 54.33 & 0.67 & 99.00 & 2.17 \\
 & 50\% & 95.33 & 0.67 & 97.33 & 2.00 \\
\bottomrule
\end{tabularx}
\caption{\textbf{Paired donor controls separate action changes from visual replacement.} Rates are percentages. Mean VAC uses 300 clips per payload. Localizer uses 300, 600, or 1,200 replaced frames per payload, depending on the swap ratio.}
\label{tab:v1_near_donor}
\end{table*}

\paragraph{Equal target calibration FAR.}
At the shared 1\% calibration FAR target, all four methods detect all 300
different-action clips per swap ratio. Localizer's frame F1 gain over Direct
narrows from 0.0129 at 12.5\% replacement to 0.0016 at 50\%. Localizer flags
5/300 clean clips and 7/300 same-action clips per ratio, versus 2/300 in each
condition for Direct, as shown in Table~\ref{tab:v1_matched_far}.

\begin{table*}[!t]
\centering\small
\setlength{\tabcolsep}{3pt}
\begin{tabular*}{\textwidth}{@{\extracolsep{\fill}}lccccccc@{}}
\toprule
\multirow{2}{*}{\textbf{Method}} & \multirow{2}{*}{\textbf{Clean FAR $\downarrow$ (\%)}} & \multicolumn{2}{c}{\textbf{12.5\% swap}} & \multicolumn{2}{c}{\textbf{25\% swap}} & \multicolumn{2}{c}{\textbf{50\% swap}} \\
\cmidrule(lr){3-4}\cmidrule(lr){5-6}\cmidrule(lr){7-8}
 & & Frame F1 $\uparrow$ & Same alert $\downarrow$ (\%) & Frame F1 $\uparrow$ & Same alert $\downarrow$ (\%) & Frame F1 $\uparrow$ & Same alert $\downarrow$ (\%) \\
\midrule
Action enc.~\cite{fernandez2024video} & 0.67 & 0.9772 & 0.33 & 0.9885 & 1.00 & 0.9963 & 0.67 \\
Quant. enc.~\cite{fernandez2024video} & 1.33 & 0.9709 & 2.00 & 0.9868 & 3.00 & 0.9967 & 2.00 \\
Direct (Ours) & 0.67 & 0.9772 & 0.67 & 0.9901 & 0.67 & 0.9967 & 0.67 \\
\rowcolor{blue!8}[3.1pt][3.1pt]Localizer (Ours) & 1.67 & 0.9901 & 2.33 & 0.9950 & 2.33 & 0.9983 & 2.33 \\
\bottomrule
\end{tabular*}
\caption{\textbf{A shared calibration target exposes the trade-off between localization and clip alerts.} The target is 1\% FAR. Frame F1 uses different-action clips. Clean FAR and same-action alert use 300 clips per condition. Direct and Localizer are SafeTraj. The encoding baselines use VideoSeal.}
\label{tab:v1_matched_far}
\end{table*}

\paragraph{Action distance and calibration on DROID.}
Using the unchanged task-disjoint DROID scores and thresholds, we rank the
1,000 test pairs by normalized action RMS distance. For each smaller calibration-set size, we draw 1,000 subsets without replacement
from the 1,000 clean calibration tasks. We recalibrate at a 1\% target FAR
for each draw and use the same 1,000 clean test tasks throughout.
Table~\ref{tab:v1_droid_calibration} reports the results.

\begin{table}[t]
\centering\small
\setlength{\tabcolsep}{3pt}
\begin{tabular*}{\columnwidth}{@{\extracolsep{\fill}}rcc@{}}
\toprule
\textbf{Tasks} & \textbf{VAC FAR $\downarrow$} & \textbf{Loc. FAR $\downarrow$} \\
\midrule
100 & 2.3 [0.7, 5.4] & 2.1 [0.2, 6.0] \\
200 & 2.1 [0.7, 3.7] & 1.6 [0.3, 3.6] \\
500 & 2.0 [1.2, 2.7] & 1.3 [0.4, 2.7] \\
1000 & 1.5 & 1.3 \\
\bottomrule
\end{tabular*}
\caption{\textbf{DROID calibration sample size.} The table reports the percentage of clean DROID test clips flagged at each calibration set size. Entries show
medians and central 95\% ranges across calibration draws. The full
calibration set gives a single result.}
\label{tab:v1_droid_calibration}
\end{table}

{
{
\subsection{Frame-Level Action-Encoding Comparison}\label{app:frame_encoding}
{ SafeTraj is compared with frame-level action-encoding baselines on 200 calibration and 300 test demonstrations from LIBERO-10 for detection and localization.} { The VideoSeal baseline uses native repeat-mode embedding with step size 4 and native frame logits.}
The raw/quantized action encoding occupies 128 bits, alongside the 128-bit key.
SafeTraj and all comparison baselines use clean calibration data to determine frame-level decision thresholds and clip decision thresholds based on the maximum frame score, each at a target false-alarm rate of 1\%.
All four methods detect every different-action replaced frame and all 300
different-action clips at each ratio. Among 2,400 clean frames, SafeTraj Direct,
SafeTraj Localizer, Action enc., and Quant. enc. flag 16, 29, 18, and 20,
respectively. These counts give frame false-alarm rates of 0.67\%, 1.21\%, 0.75\%, and 0.83\% in the same order. Their maximum-frame
decisions flag 2, 5, 2, and 4 of 300 clean clips, respectively.
At 25\% replacement, frame F1 is 0.9901, 0.9950, 0.9885, 0.9868;
at 50\%, 0.9967, 0.9983, 0.9963, 0.9967, in the same method order.
Frame F1 compares flagged and true replaced frames within different-action
clips. Localizer flags 5 of 300 clean clips and Direct flags 2 of 300. At each replacement ratio, Localizer flags 7 of 300 same-action clips and Direct flags 2 of 300.
}
}

\subsection{Wrong-Key Rejection and Key-Conditioned Source Checking}
\label{app:wrong_key_authentication}

\paragraph{Experimental setup.}
{ SafeTraj checks registered-key matching using the recovered source component.}  The
positive pairs combine a protected trajectory with its correct 64-bit key.  { The key-matching evaluation includes three negative sets: recovered watermarks paired with keys from other trajectories, recovered watermarks paired with random 64-bit keys, and original unwatermarked clips paired with registered keys.}

{ SafeTraj's key-matching evaluation uses 1,000 LIBERO-90 validation clips in a task-stratified, disjoint split of 200 calibration and 800 test clips.}  A single
threshold is selected from the pooled calibration negatives such that the
empirical calibration false-accept rate is at most 1\%, and is then held
fixed for all test conditions.  

\begin{figure*}[htbp]
\centering
\includegraphics[width=\textwidth]
{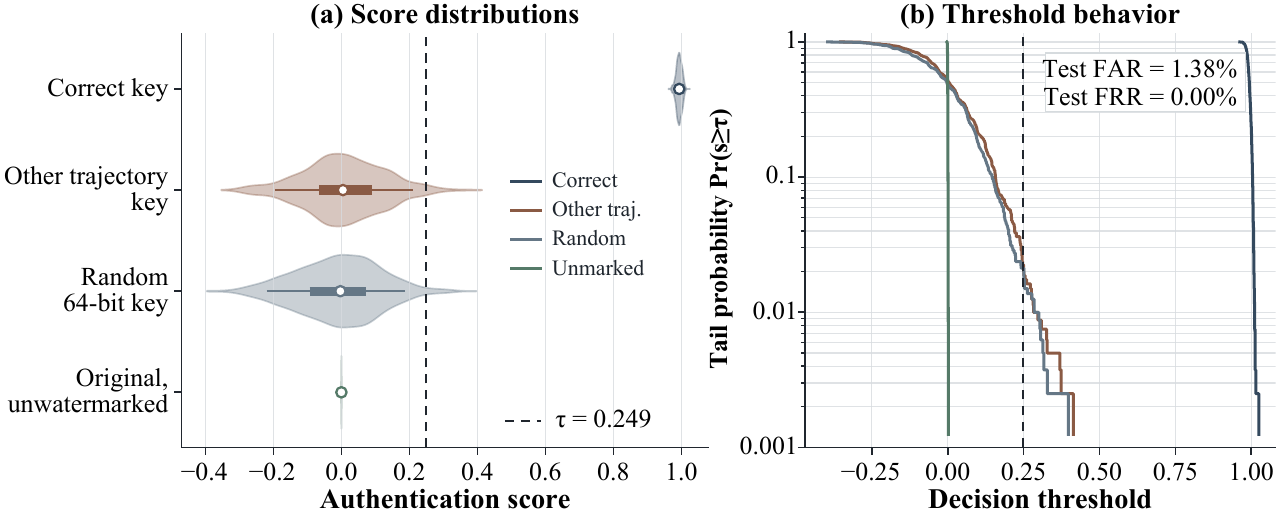}
\caption{\textbf{Source scores measure separation between correct-key and wrong-key trials.} Left: score medians and 25--75\% and 5--95\% intervals. Correct pairs protected clips with their registered keys. Other traj. uses keys from other trajectories. Random uses random 64-bit keys. Unmarked pairs original unwatermarked clips with their registered keys. Right: tail probabilities across thresholds on a log scale. The dashed line marks the threshold calibrated on pooled negative trials at a target false-accept rate of 1\%. \CaptionGuidance{Correct-key scores should exceed the cutoff. Lower false-accept and false-reject rates are better.}}
\label{fig:app_source_score_distributions}
\end{figure*}

\paragraph{Results and analysis.}
Figure~\ref{fig:app_source_score_distributions} shows that correct-key pairs
rank above the three negative sets, while unwatermarked clips remain close to
the wrong-key distributions.  The realized test FAR is higher than the
calibration target for the two wrong-key conditions, although none of 800 correct-key trials is rejected. The pooled false-accept rate uses 2,400 negative trials, with 800 trials in each group.  

\subsection{Localized and Temporally Misaligned ActionTamper}
\label{app:localized_action_tamper}

\paragraph{Experimental setup.}
We keep the protected video and receiver key fixed and change only the
candidate actions.

The evaluation uses 200 calibration and 300 test clips from held-out tasks.
We test non-circular shifts of $\pm1$, $\pm2$, and $\pm4$ steps, with boundary
actions repeated as needed. For localized replacement or scaling, we modify a
contiguous 12.5\%, 25\%, or 50\% of each action sequence. Replacement uses a
segment from another clip and scaling uses $\times0.5$ or $\times2$.
The gripper edit flips the sign of its commands. We fix one detection
threshold across edits at a 1\% target FAR on clean calibration clips.
Each edit also has a separate calibration threshold for diagnostic F1.

\begin{figure*}[htbp]
\centering
\includegraphics[width=\textwidth]
{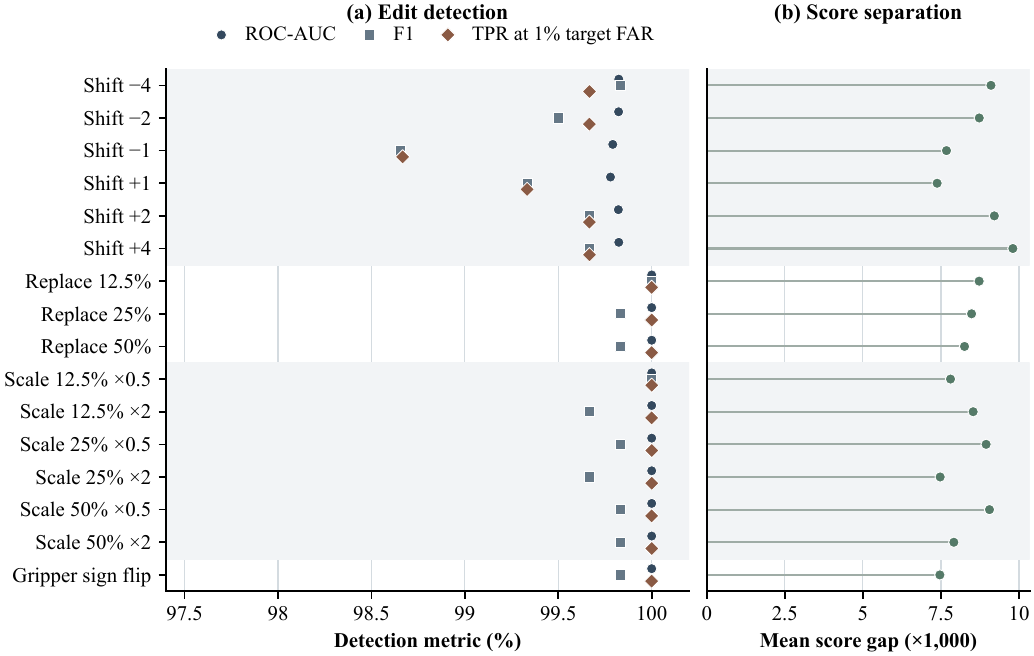}
\caption{\textbf{Detection scores compare the difficulty of identifying different action edits.}
Each row compares 300 edited LIBERO-10 clips with their 300 clean counterparts.
Left: ROC-AUC, clip F1 at an edit-specific calibration threshold, and TPR
at the shared 1\% clean calibration FAR target. Right: mean edited-minus-clean
score gap over the 300 pairs.
\CaptionGuidance{Higher detection scores and a larger gap indicate stronger separation.}}
\label{fig:app_local_action_tamper}
\end{figure*}

\paragraph{Results and analysis.}
In Fig.~\ref{fig:app_local_action_tamper}, one-step shifts yield the lowest TPR at the shared threshold, with 296/300
detections for $-1$ and 298/300 for $+1$. Each two- or four-step shift yields
299/300 detections, and all other edits yield 300/300 per condition.
The threshold flags 3/300 clean test clips.

\begin{figure*}[!t]
\centering
\includegraphics[width=\textwidth]
{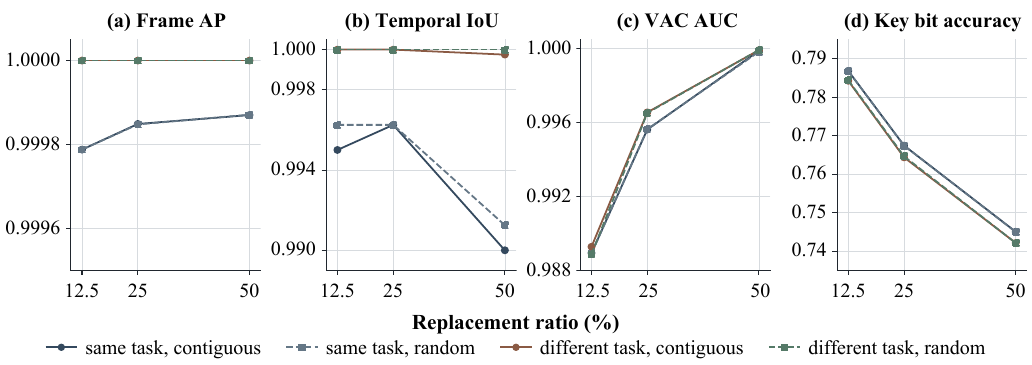}
\caption{\textbf{Increasing visual replacement tests the robustness of localization and clip detection.} Curves compare same-task and different-task donors under contiguous or random replacement. Per condition, frame AP ranks all 6,400 test frames, and temporal IoU averages overlap over 800 edited clips. VAC AUC compares the 800 edited clips with their clean counterparts. Key bit accuracy uses the 64 receiver-key bits per edited clip.}
\label{fig:app_visualswap_generalization}
\end{figure*}

\subsection{VisualSwap with Mixed Sources}
\label{app:visualswap_generalization}

\paragraph{Experimental setup.}
We insert independently watermarked frames from same-task or different-task
donors using contiguous or random masks. Each inserted frame carries the
donor's action payload and 64-bit key. We replace 12.5\%, 25\%, or 50\% of
each eight-frame clip and evaluate consistency against the receiver's actions.

The fixed 1,000 LIBERO-90 validation clips are divided into task-stratified,
non-overlapping sets of 200 calibration and 800 test clips.  One frame-level
threshold is selected by maximizing F1 over all donor, pattern, and ratio
conditions in the calibration split, and is then held fixed throughout the
test.  VAC AUC distinguishes clean protected clips from visually swapped
clips, while key accuracy measures recovery of the receiver key after donor
frames are inserted.

\paragraph{Results and analysis.}
As shown in Fig.~\ref{fig:app_visualswap_generalization}, frame-level
localization generalizes across all tested donor and temporal-pattern choices.
Different-task donors are easier to localize than same-task donors, consistent
with their larger visual and action discrepancy.  { The localization head produces similar trends for contiguous and random replacements across the tested temporal patterns.}

The clip-level VAC signal becomes stronger as more frames are replaced, while
receiver-key recovery weakens because inserted frames carry the donor key and
global set pooling combines evidence from two sources.  { The same-key controls in the main paper separately examine the action-payload contribution.}

\subsection{LIBERO-Spatial Sequential Evaluation}

{ FWT and AUC are averaged over all ten tasks; NBT is averaged over the first nine tasks. } The three paired runs show variation in transfer, learning-curve area, and forgetting, as shown in Table~\ref{tab:libero_spatial_task_metrics}.

\begin{table}[t]
\centering\small
\begin{tabular*}{\columnwidth}{@{\extracolsep{\fill}}lrrr@{}}
\toprule
\textbf{Run} & \textbf{\boldmath $\Delta$FWT} & \textbf{\boldmath $\Delta$AUC} & \textbf{\boldmath $\Delta$NBT}\\
\midrule
1 & $+0.012$ & $-0.006$ & $+0.012$\\
2 & $+0.018$ & $+0.020$ & $-0.035$\\
3 & $+0.072$ & $+0.018$ & $+0.071$\\
Mean & $+0.034$ & $+0.011$ & $+0.016$\\
\bottomrule
\end{tabular*}
\caption{\textbf{Paired LIBERO-Spatial policy results.} Differences are watermarked-training minus original-training results, calculated from reported per-run means. Higher NBT indicates more forgetting.}
\label{tab:libero_spatial_task_metrics}
\end{table}

\subsection{Detailed Supplementary Evaluation Results}
\subsubsection{Paired nearest-donor controls}
\begin{figure}[!htb]
\centering
\includegraphics[width=\columnwidth]{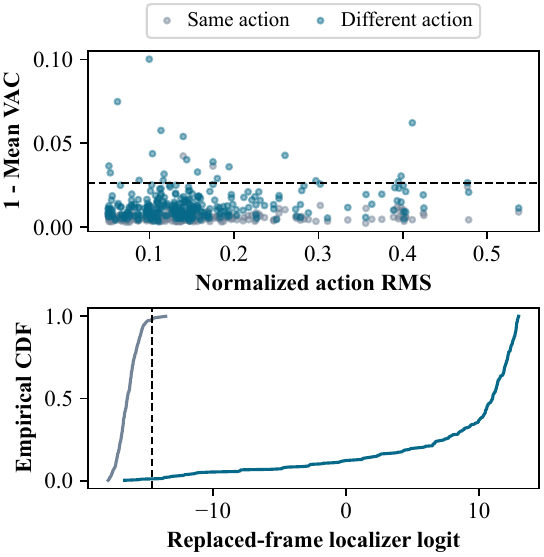}
\caption{\textbf{Paired replacements at 12.5\% isolate the effect of action changes on SafeTraj detection scores.} For contiguous replacement, 300 matched receiver--donor pairs differ only in the donor action payload. The top panel plots one minus mean VAC against action distance. The bottom panel shows the distribution of localizer scores on replaced frames. \CaptionGuidance{Different-action scores should exceed the dashed cutoffs and same-action scores should stay below.}}
\label{fig:supp-detail-01}
\end{figure}

Table~\ref{tab:v1_near_donor} reports both contiguous and random replacements. Figure~\ref{fig:supp-detail-01} shows the scores for a representative sparse swap.

\subsubsection{Frame subset audit}
\begin{table*}[!t]
\centering\small
\setlength{\tabcolsep}{3pt}
\begin{tabularx}{\textwidth}{lr*{9}{>{\centering\arraybackslash}X}}
\toprule
\multirow{2}{*}{\textbf{Retained}} & \multirow{2}{*}{\textbf{Trials}} & \multicolumn{3}{c}{\textbf{12.5\% swap}} & \multicolumn{3}{c}{\textbf{25\% swap}} & \multicolumn{3}{c}{\textbf{50\% swap}} \\
\cmidrule(lr){3-5}\cmidrule(lr){6-8}\cmidrule(lr){9-11}
 & & Survived & Hit $\uparrow$ & Alert $\downarrow$ & Survived & Hit $\uparrow$ & Alert $\downarrow$ & Survived & Hit $\uparrow$ & Alert $\downarrow$ \\
\midrule
1/8 & 1500 & 186 & 153 & 15 & 366 & 295 & 17 & 769 & 625 & 9 \\
2/8 & 1500 & 384 & 384 & 18 & 641 & 636 & 10 & 1190 & 1134 & 5 \\
4/8 & 1500 & 756 & 756 & 13 & 1171 & 1171 & 6 & 1474 & 1471 & 1 \\
6/8 & 1500 & 1123 & 1123 & 8 & 1436 & 1436 & 0 & 1500 & 1500 & 0 \\
8/8 & 300 & 300 & 300 & 0 & 300 & 300 & 0 & 300 & 300 & 0 \\
\bottomrule
\end{tabularx}
\caption{\textbf{Frame retention separates evidence loss from detector misses.} Trials pool masks over 300 clips per swap ratio. Hit counts Localizer-max detections among trials with a surviving replaced frame. Alert counts detections in trials with no replaced frame left.}
\label{tab:supp-frame-counts}
\end{table*}
With four frames retained and 12.5\% replacement, Localizer-max detects all
756 trials with surviving replacement evidence and flags 13 trials in which
the replaced frame was lost. The all-trial alert rate is therefore
$769/1500=51.3\%$, as in main Table~7. The separate clean control produces
22 alerts in 1,500 trials. Five masks are drawn for each of the 300
demonstrations at this retention level.

\subsubsection{DROID action-distance strata}
\begin{table*}[!t]
\centering\small
\setlength{\tabcolsep}{3pt}
\begin{tabularx}{\textwidth}{cl*{6}{>{\centering\arraybackslash}X}}
\toprule
\multirow{2}{*}{\textbf{Quartile}} & \multirow{2}{*}{\textbf{RMS range}} & \multicolumn{2}{c}{\textbf{12.5\% swap}} & \multicolumn{2}{c}{\textbf{25\% swap}} & \multicolumn{2}{c}{\textbf{50\% swap}} \\
\cmidrule(lr){3-4}\cmidrule(lr){5-6}\cmidrule(lr){7-8}
 & & VAC $\uparrow$ & Loc. $\uparrow$ & VAC $\uparrow$ & Loc. $\uparrow$ & VAC $\uparrow$ & Loc. $\uparrow$ \\
\midrule
1 & 0.000--0.164 & 25/4 & 241/12 & 63/4 & 241/13 & 179/4 & 241/15 \\
2 & 0.164--0.230 & 14/6 & 250/4 & 79/5 & 250/5 & 233/5 & 250/8 \\
3 & 0.230--0.316 & 15/4 & 250/6 & 93/4 & 250/6 & 244/3 & 250/6 \\
4 & 0.316--0.723 & 11/0 & 250/3 & 110/0 & 250/4 & 248/0 & 250/4 \\
\bottomrule
\end{tabularx}
\caption{\textbf{DROID detection is compared across action-distance quartiles.} For each method, entries give detections on different-action clips and alerts on same-action clips, in that order. Each count has a denominator of 250 per payload condition and quartile. RMS ranges are in normalized action units.}
\label{tab:supp-droid-distance}
\end{table*}

\subsubsection{Calibration operating points}
\begin{figure*}[!t]
\centering
\makebox[.32\textwidth][c]{\includegraphics[height=.32\textwidth]{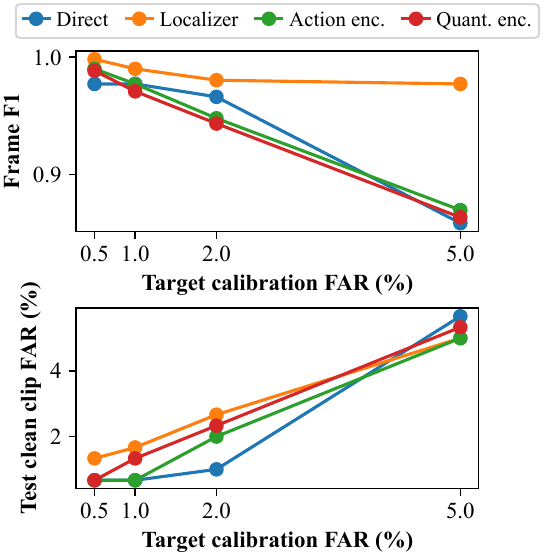}}\hfill
\makebox[.32\textwidth][c]{\includegraphics[height=.32\textwidth]{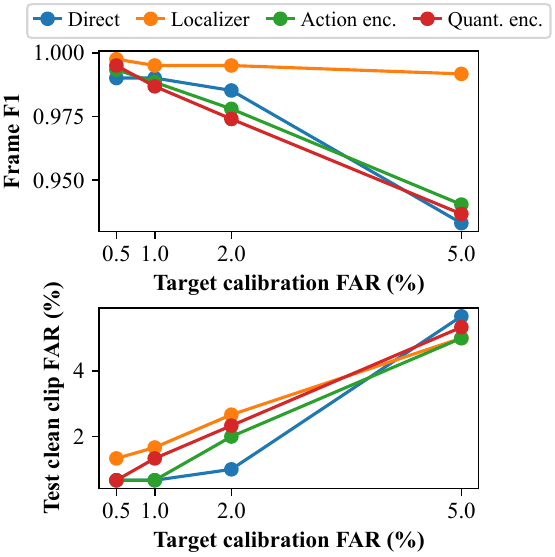}}\hfill
\makebox[.32\textwidth][c]{\includegraphics[height=.32\textwidth]{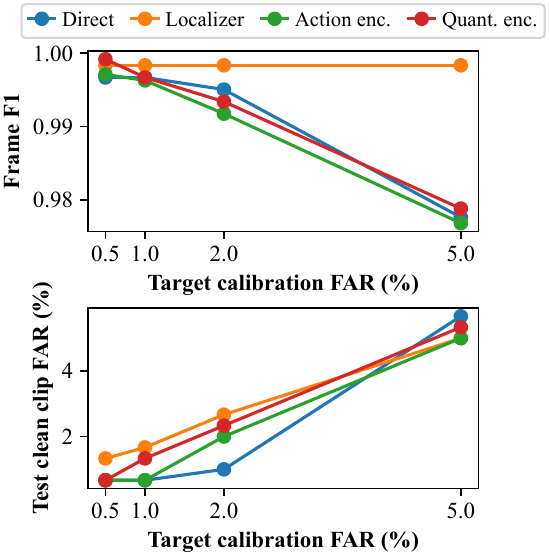}}
\caption{\textbf{False-alarm operating points at 12.5\%, 25\%, and 50\% replacement, from left to right.} Method thresholds are calibrated on clean data. Frame F1 and clean clip false alarms are evaluated on the test split.}
\label{fig:supp-calibration-sweep}
\end{figure*}

Table~\ref{tab:v1_matched_far} reports the shared 1\% target. The sweep in
Figure~\ref{fig:supp-calibration-sweep} shows clean clip false alarms and
frame F1 at other targets.

\begin{table*}[!t]
\centering
\begin{tabular*}{\textwidth}{@{\extracolsep{\fill}}llrrrrr@{}}
\toprule
\textbf{Target} & \textbf{Method} & \textbf{Detections} & \textbf{Clean alerts} & \textbf{Same-action alerts} & \textbf{Unreplaced frame alerts} & \textbf{Frame F1} \\
\midrule
0.5\% & Action enc. & 300 & 2 & 1 & 6 & 0.9901 \\
0.5\% & Quant. enc. & 300 & 2 & 3 & 7 & 0.9885 \\
0.5\% & Direct & 300 & 2 & 2 & 14 & 0.9772 \\
0.5\% & Localizer & 300 & 4 & 4 & 1 & 0.9983 \\
1\% & Action enc. & 300 & 2 & 1 & 14 & 0.9772 \\
1\% & Quant. enc. & 300 & 4 & 6 & 18 & 0.9709 \\
1\% & Direct & 300 & 2 & 2 & 14 & 0.9772 \\
1\% & Localizer & 300 & 5 & 7 & 6 & 0.9901 \\
2\% & Action enc. & 300 & 6 & 4 & 33 & 0.9479 \\
2\% & Quant. enc. & 300 & 7 & 10 & 36 & 0.9434 \\
2\% & Direct & 300 & 3 & 3 & 21 & 0.9662 \\
2\% & Localizer & 300 & 8 & 8 & 12 & 0.9804 \\
\bottomrule
\end{tabular*}
\caption{\textbf{Detection and localization across false-alarm targets at 12.5\% frame replacement.} Each clip count has a denominator of 300. We count alerts among the 2,100 unreplaced frames in mismatched clips. At the 1\% calibration target, the paired demonstration bootstrap gives a 95\% interval of -0.0160--0.0385 for the Localizer minus Action enc. frame F1 difference.}
\label{tab:supp-operating-points}
\end{table*}

At the 0.5\% calibration target, both Localizer and Action enc. detect 300 of 300 mismatched clips. Localizer alerts on one unreplaced frame versus six for Action enc. and on four clean clips versus two for Action enc. The paired 95\% intervals for the frame F1 difference at the three targets all include zero.

\subsubsection{DROID calibration sample size}
Table~\ref{tab:v1_droid_calibration} gives the central 95\% range of clean
test false-alarm rates across calibration draws on a fixed test set.

\subsection{Experimental Details}
\label{app:experimental_details}

{
\subsubsection{Datasets and Payloads}
\label{app:datasets_payloads}
SafeTraj embeds a 64-bit trajectory key and a 64-dimensional continuous action representation.
}

{
\subsubsection{Network Implementation}
\label{app:network_implementation}
The action encoder uses a width-128 temporal projection, depth-wise temporal convolution, and a four-layer eight-head Transformer; its statistics branch uses per-dimension means, standard deviations, and mean absolute temporal differences. The frame feature extractor is a three-stage ConvNeXt, the set pool is a two-layer, width-192, six-head Set Transformer, and the localization head uses a two-layer Set Transformer followed by a frame-wise MLP. The visual embedder uses ConvNeXt fusion, PixelShuffle decoding, and full-resolution refinement. Action normalization and resampling to 16 steps are described in Section~\ref{app:causal_clip_construction}.
}

{
\subsubsection{Training Gradients}
\label{app:training_gradients}
Visual embedding and recovery use stop-gradient action representations as
supervision targets. The action encoder is updated through action-side
hard-negative constraints and ordered action reconstruction. Haar texture maps are detached, and quantization rounding uses straight-through gradients. The recovery branch uses non-replaced frames, while the localization branch uses VisualSwap frames and labels, with $y_{i,t}=1/0$ denoting replaced and unchanged frames, respectively.
}

{
\subsubsection{Ablation Settings}
\label{app:ablation_settings}
The two action-binding ablation models each receive 2,000 parameter updates; the ablated model deterministically shuffles action pairs within batches while retaining the original supervision targets, compared with correct pairing. The localization-context ablation uses a fixed DROID action mapping and 200 calibration and 300 unseen test tasks, without calibration/test task overlap; its action-encoding comparison uses the same 300 pairs. The three aggregator variants each receive 8,640 end-to-end parameter updates and are evaluated on 1,000 LIBERO-90 trajectories as retained frames decrease from eight to one.

Localization-context comparisons use paired bootstrap resampling over tasks to estimate 95\% confidence intervals, applying the same sampled tasks to all methods in each resample. Relative to direct scoring, the context head has a frame TPR difference of 0.0367, with a 95\% confidence interval of $[0.0167, 0.0600]$. The frame TPR difference between unquantized action encoding and the context head is $-0.0033$, with a 95\% confidence interval of $[-0.0100, 0.0000]$.
}

\subsubsection{Causal Clip Construction and Dataset Publication}
\label{app:causal_clip_construction}

{ SafeTraj partitions each demonstration into consecutive visual chunks of $T=8$ frames.}  The START chunk carries the trajectory’s 64-bit key and uses a zero action component. The verifier computes VAC from visual chunks with a preceding action interval.  Every subsequent visual
chunk is conditioned on the complete action chunk immediately preceding it.
Consequently, the largest action index used to construct a watermark is always
strictly smaller than the smallest frame index carrying that watermark.  The
preceding eight actions are normalized using fixed LIBERO controller limits
and linearly resampled to $L=16$ inputs for the ActionEncoder.  { SafeTraj retains the original length of incomplete terminal action histories.}  The published trajectory retains the original action tail. Binding scores use action intervals with a subsequent visual carrier.

Dataset publication follows exactly the same causal convention used during
training and verification.  For each demonstration, one key is independently
sampled and reused across all of its chunks.  Only
\texttt{agentview\_rgb} is modified; actions, simulator states, rewards,
timestamps, proprioceptive observations, and \texttt{eye\_in\_hand\_rgb} are
copied without numerical modification.  Protected frames are quantized to
8-bit RGB before being written to HDF5.  { The verifier stores trajectory keys and causal chunk boundaries in a dedicated manifest; the policy consumes the original observation and action fields.}  { After temporal subsampling, the verifier aligns retained frames to the manifest using original frame indices or an equivalent mapping. An alignment failure triggers an insufficient-synchronization-evidence result.}

The manifest supplies the registered key, chunk boundaries, and alignment information. The protected observations carry the action representation. The publisher embeds the representation of each completed action interval in the subsequent visual chunk. The verifier uses the surviving aligned carrier frames as evidence for the corresponding action interval.

We apply the eight-frame publication rule to the original lengths of 300 LIBERO-10 and 1,000 DROID receiver demonstrations. Under this rule-based estimate, the median published action coverage and its fifth and 95th percentiles are 98.35\% [96.67\%, 99.62\%] for LIBERO-10 and 98.06\% [94.12\%, 99.63\%] for DROID. With independently sampled frame retention at probability 0.5 and known indices, the corresponding observable coverage is 97.98\% [95.60\%, 99.40\%] and 97.20\% [91.95\%, 99.47\%]. The denominator is the original action length of each demonstration.

\subsubsection{Downstream Policy Evaluation}
\label{app:downstream_policy_evaluation}

{ SafeTraj's downstream evaluation compares policies trained on original and watermarked data. The reported LIBERO-Spatial evaluation includes three paired runs.

SafeTraj's downstream evaluation follows the official LIBERO Sequential learning protocol. Each suite contains ten tasks with 50 demonstrations per task. The downstream BCRNN policy is continuously fine-tuned over tasks in the official order. The policy uses a ResNet visual encoder, a two-layer LSTM with hidden size 1024, a GMM action head, and sequences of length 10. Inputs include agent-view and eye-in-hand RGB observations, joint and gripper states, and BERT task embeddings, with the official image augmentation pipeline. The downstream policy is trained on each task for 50 epochs with a batch size of 32 using AdamW, an initial learning rate of $10^{-4}$, and cosine decay to $10^{-5}$. Evaluation occurs every five epochs with 20 simulator rollouts, each with a horizon of 600 steps.

Downstream results are compared in paired runs within each suite and reported as means and standard errors across repeated runs. Each rollout begins with five zero-action stabilization steps after initialization.}

\subsubsection{Codec Evaluation}
\label{app:codec_efficiency}
Codec robustness uses differentiable JPEG and H.264 approximations during
training, while reported real-codec evaluation uses PIL JPEG and PyAV/libx264
on complete clips.

\begin{table*}[!t]
\centering
\begin{tabular*}{\textwidth}{@{\extracolsep{\fill}}lrrrrrr@{}}
\toprule
\textbf{Stage} & \textbf{Batch} & \textbf{Params (M)} & \textbf{Median ms} & \textbf{P95 ms} & \textbf{Frames/s} & \textbf{Extra peak MiB} \\
\midrule
Publish & 1 & 1.30 & 10.60 & 11.24 & 749 & 61.0 \\
Verify & 1 & 6.38 & 16.36 & 17.46 & 485 & 22.4 \\
Publish & 32 & 1.30 & 25.84 & 27.99 & 9980 & 1904.2 \\
Verify & 32 & 6.38 & 19.01 & 19.60 & 13502 & 704.0 \\
\bottomrule
\end{tabular*}
\caption{\textbf{Model inference cost for publication and verification.} Eight-frame $128\times128$ clips are resident on one NVIDIA RPBZZZ6 in FP32. Measurements use 20 warm-up passes and 100 synchronized repetitions. We report the increase in peak memory relative to the pre-timing allocation.}
\label{tab:supp-inference-cost}
\end{table*}

\subsection{Baseline Evaluation Protocol}
\label{app:baseline_protocol}

\subsubsection{Checkpoints and Payloads}
\label{app:baseline_checkpoints_payloads}
{ SafeTraj's external-baseline comparison uses released weights for zero-shot evaluation on LIBERO.}  MBRS, CIN, SepMark, TrustMark-Q, and VideoSeal use official
source code and released checkpoints.  HiDDeN$^\dagger$ uses the public 48-bit
community replicate linked by the VideoSeal documentation because the original
authors released no pretrained weights.  { HiDDeN$^\dagger$ uses 48 bits; MBRS, CIN, and SepMark use 30 bits; TrustMark-Q uses the 100-bit Q model with error-correcting codes disabled; VideoSeal uses the 256-bit image model with video-repeat embedding at a step size of 4.}

\subsubsection{Preprocessing and Temporal Aggregation}
\label{app:preprocessing_temporal_aggregation}
All methods follow an embed--uint8 round-trip--decode pipeline.  { Image-watermarking baselines process inputs frame-wise, while VideoSeal retains its native video protocol.}  TrustMark-Q
averages frame-wise sigmoid probabilities, whereas VideoSeal averages
frame-wise logits to recover one clip-level { watermark}.  { SafeTraj's baseline comparison uses each method's native visual-watermark embedding and decoding interface.}

\subsubsection{Robustness Settings and Crop Analysis}
\label{app:robustness_crop_analysis}
The strength sweeps use Gaussian noise
$\sigma\in\{0.01,0.02,0.05\}$, rescaling
$r\in\{0.75,0.5,0.25\}$, crop keep areas of $90\%$, $70\%$, and $50\%$,
real JPEG QF $\in\{90,70,50,30\}$, real H.264 CRF
$\in\{18,23,28,35,40\}$, and frame survival rates of $100\%$, $75\%$, $50\%$,
$25\%$, and $12.5\%$.  Cropping is the weakest tested transformation, and
recovery is already degraded on the corresponding clean evaluation inputs.
{ The crop sweep quantifies how reduced spatial support affects recovery.}

{
For the media curves in main Figure 5, we train a separate checkpoint for each processing type. The clean crop reference and the cropped result use the same crop-trained checkpoint. Main Table 5 compares recovery with released visual-watermark checkpoints in their native configurations. Main Table 6 compares visual fidelity for the action-binding task.

\subsection{Threat Model Details}
\label{app:threat_model_details}
Standard data pipelines may transcode, crop, rescale, re-encode, temporally
subsample, or drop frames.  SafeTraj treats these content-preserving operations
as benign transformations.  The adversary acts after dataset release and may
perform VisualSwap through full or partial cross-trajectory frame replacement,
or ActionTamper through action scaling, reversal, and shuffling.  SafeTraj's media-robustness evaluation covers Gaussian noise, rescaling, cropping, JPEG, H.264, and frame dropping.  { The publisher retains model parameters and internal features under the black-box threat model.} The main evaluation concerns dataset-side binding consistency and
localization of binding-disrupting visual replacement. { Key-based source checking provides auxiliary evidence.}
}

\subsection{Implementation Algorithms}
\label{app:implementation_algorithms}

The following pseudocode records the implementation details that are easiest to
misinterpret from equations alone: the boundary convention of causal
publication, the separation of recovery and localization branches during
training, and the aggregation order used for a full-trajectory verdict.  The
three algorithms use consistent notation, and all action-dependent losses and
scores are masked by the causal-validity indicator $b$.

\begin{algorithm}[!htb]
\caption{Causal publication of a protected trajectory}
\label{alg:causal_publication}
\begin{algorithmic}[1]
\REQUIRE Aligned trajectory $(V,A,\tau)$ of length $N$; chunk size $C\geq2$
\REQUIRE Action encoder $\mathcal{E}_a$; frame embedder $G_\theta$
\ENSURE Protected frames $V^{\mathrm{w}}$; unchanged $(A,\tau)$; key $k$; manifest $M$
\STATE Sample one trajectory key $k\in\{-1,+1\}^{64}$
\STATE $V^{\mathrm{w}}\leftarrow[\,]$, $M\leftarrow[\,]$, $u\leftarrow0$
\FOR{$s=0,C,2C,\ldots$ while $s<N$}
    \STATE $e\leftarrow\min(s+C,N)$; $X\leftarrow V[s:e]$
    \IF{$s=0$}
        \STATE $z^{\mathrm{c}}\leftarrow\mathbf{0}_{64}$; $H\leftarrow\varnothing$; $b\leftarrow0$
    \ELSE
        \STATE $H\leftarrow[s-C,s)$; $b\leftarrow1$; $u\leftarrow s$
        \STATE $z^{\mathrm{c}}\leftarrow\mathcal{E}_a(\mathcal{R}_L(A[H]))$
    \ENDIF
    \STATE $w\leftarrow[\sqrt{64}\,\operatorname{sg}(z^{\mathrm{c}})\Vert k]$
    \FOR{each frame $x$ in $X$}
        \STATE $x^{\mathrm{w}}\leftarrow Q_8\!\left(x+G_\theta(x,w,q(x))\right)$
        \STATE Append $x^{\mathrm{w}}$ to $V^{\mathrm{w}}$
    \ENDFOR
    \STATE Append $(s,e,H,b)$ to $M$
\ENDFOR
\STATE Record the deliberately unbound action tail $A[u:N]$ in $M$
\RETURN $(V^{\mathrm{w}},A,\tau)$, $k$, and $M$
\end{algorithmic}
\end{algorithm}

Quantization precedes all evaluation attacks.

\begin{algorithm}[!htb]
\caption{One joint SafeTraj training step}
\label{alg:safetraj_training}
\begin{algorithmic}[1]
\REQUIRE Batch of current visual chunks $V$, resampled preceding actions $\bar A$
\REQUIRE Causal-validity mask $b$; training step $r$; model parameters $\Theta$
\ENSURE Updated parameters $\Theta$
\STATE Sample independent keys $k\in\{-1,+1\}^{64}$
\STATE $z\leftarrow\mathcal{E}_a(\bar A)$; $z^{\star}\leftarrow\operatorname{sg}(z)$
\STATE $z^{\mathrm{c}}\leftarrow b\odot z^{\star}$
\STATE $V^{\mathrm{w}}\leftarrow Q_8\!\left(V+G_\theta(V,[\sqrt{64}z^{\mathrm{c}}\Vert k],q(V))\right)$
\STATE Compute $\mathcal{L}_{\mathrm{vis}}(V^{\mathrm{w}},V)$
\STATE $(\widetilde V,S)\leftarrow\textsc{TemporalEditAndDistort}(V^{\mathrm{w}})$
\STATE $F\leftarrow F_\psi(\widetilde V)$; $(\hat z,\hat k)\leftarrow P_\omega(F)$
\STATE Compute $\mathcal{L}_{\mathrm{rec}}$ from set recovery, frame recovery, and clean-key suppression
\STATE $\mathcal{T}(\bar A)\leftarrow\textsc{HardNegatives}(\bar A,\alpha)$
\STATE Compute $\mathcal{L}_{\mathrm{VAC}}$ from symmetric InfoNCE, hard-negative margins, and reconstruction
\STATE $(V^{\mathrm{swap}},y)\leftarrow\textsc{VisualSwap}(\widetilde V)$ with detached donors
\STATE $F^{\mathrm{swap}}\leftarrow F_\psi(V^{\mathrm{swap}})$
\FOR{each surviving frame $t$}
    \STATE $\hat z^{(t)}\leftarrow P_\omega(\{F^{\mathrm{swap}}_t\})$
    \IF{$b=1$}
        \STATE $c_t\leftarrow\cos(\hat z^{(t)},z^{\star})$
    \ELSE
        \STATE $c_t\leftarrow0$
    \ENDIF
\ENDFOR
\STATE $\ell\leftarrow H_\phi(F^{\mathrm{swap}},c)$
\STATE $\mathcal{L}_{\mathrm{loc}}\leftarrow\operatorname{BCE}_{\mathrm{logit}}(\ell,y)$
\STATE Set the scheduled task weights at step $r$
\STATE Combine the four weighted objectives to obtain $\mathcal{L}$
\STATE Update $\Theta$ by back-propagating $\mathcal{L}$
\RETURN $\Theta$
\end{algorithmic}
\end{algorithm}

In Algorithm~\ref{alg:safetraj_training}, the recovery branch uses retained frames from the original trajectory. The localization branch uses VisualSwap replacements and their frame-level labels.  For START samples with $b=0$, { the action component of the watermark is fixed to zero} and action recovery and VAC terms are masked; its localization
compatibility feature is defined as zero, while key recovery, clean
suppression, visual fidelity, and localization remain active.  The hard-negative
weights decrease continuously for transformations that are nearly identical to
the original action sequence after fixed controller-limit normalization.  Here,
$\textsc{HardNegatives}(\bar A,\alpha)$ returns $\alpha\bar A$, temporal
reversal, deterministic temporal shuffling, and $\bar A/\alpha$.

Algorithm~\ref{alg:causal_verification} summarizes observed chunk evidence along a trajectory. The main paper evaluates clip-level Localizer-max decisions. The trajectory summary averages the source score across observed visual chunks and VAC across observed binding-valid chunks. The frame-alert fraction is computed over retained frames, including START frames. Branch labels describe the score that crossed its threshold. Visual replacement can also lower VAC.

A pass means that the aggregate scores satisfy their thresholds on the observed evidence. In a 24-step trajectory, visual chunks 2 and 3 carry actions 1--8 and 9--16, respectively. The final eight actions have no subsequent carrier. If visual chunk 2 is missing, visual chunk 3 provides evidence for verifying actions 9--16. The receiver can verify 8 of 24 actions in this example, and the published binding covers 16 of 24 actions. The manifest and the returned chunk records identify both gaps.

\begin{algorithm}[!t]
\caption{\textbf{Trajectory-level summary of observed binding evidence.}}
\label{alg:causal_verification}
\fontsize{7.5pt}{8.6pt}\selectfont
\begin{algorithmic}[1]
\REQUIRE Candidate actions $\widetilde A$ of original length $N$; surviving
frames $\widetilde V_S$ with original indices $S$; registered key $k$; manifest $M$
\REQUIRE Calibrated thresholds $(\eta_{\mathrm{key}},\eta_{\mathrm{VAC}},
\eta_{\mathrm{loc}},\eta_{\mathrm{frac}})$
\ENSURE Verdict; per-frame probabilities; chunk records; unbound action range
\STATE $K\leftarrow[\,]$, $U\leftarrow[\,]$, $L\leftarrow[\,]$, $R\leftarrow[\,]$
\IF{$S$ is unavailable or not aligned to the original index space in $M$}
    \STATE $d\leftarrow\textsc{InsufficientEvidence}$; \RETURN $d,L,R$, and the unbound action range
\ENDIF
\FOR{each chunk record $(s,e,H,b)$ in $M$}
    \STATE $X\leftarrow\{\widetilde v_t:t\in S\cap[s,e)\}$
    \IF{$X=\varnothing$}
        \STATE Continue to the next manifest chunk
    \ENDIF
    \IF{$b=1$}
        \STATE $z_{\mathrm{cand}}\leftarrow\mathcal{E}_a(\mathcal{R}_L(\widetilde A[H]))$
    \ELSE
        \STATE $z_{\mathrm{cand}}\leftarrow\mathbf{0}_{64}$
    \ENDIF
    \STATE $F\leftarrow F_\psi(X)$; $(\hat z,\hat k)\leftarrow P_\omega(F)$
    \STATE $s_{\mathrm{key}}\leftarrow\hat k^\top k/64$; append $s_{\mathrm{key}}$ to $K$
    \IF{$b=1$}
        \STATE $s_{\mathrm{VAC}}\leftarrow\cos(\hat z,z_{\mathrm{cand}})$; append it to $U$
    \ELSE
        \STATE $s_{\mathrm{VAC}}\leftarrow\bot$
    \ENDIF
    \FOR{each frame feature $F_t$ in $F$}
        \STATE $\hat z^{(t)}\leftarrow P_\omega(\{F_t\})$
        \IF{$b=1$}
            \STATE $c_t\leftarrow\cos(\hat z^{(t)},z_{\mathrm{cand}})$
        \ELSE
            \STATE $c_t\leftarrow0$
        \ENDIF
    \ENDFOR
    \STATE $p\leftarrow\sigma(H_\phi(F,c))$; append all entries of $p$ to $L$
    \STATE Append $(s,e,H,b,s_{\mathrm{key}},s_{\mathrm{VAC}})$ to $R$
\ENDFOR
\STATE $\bar s_{\mathrm{key}}\leftarrow\operatorname{mean}(K)$ if $K\neq\varnothing$
\STATE $\bar s_{\mathrm{VAC}}\leftarrow\operatorname{mean}(U)$ if $U\neq\varnothing$
\STATE $\rho\leftarrow |L|^{-1}\sum_{p\in L}\mathbf{1}[p>\eta_{\mathrm{loc}}]$ if $L\neq\varnothing$
\IF{$K=\varnothing$}
    \STATE $d\leftarrow\textsc{InsufficientEvidence}$
\ELSIF{$\bar s_{\mathrm{key}}<\eta_{\mathrm{key}}$}
    \STATE $d\leftarrow\textsc{Unauthenticated}$
\ELSIF{$U=\varnothing$}
    \STATE $d\leftarrow\textsc{InsufficientActionEvidence}$
\ELSIF{$\bar s_{\mathrm{VAC}}<\eta_{\mathrm{VAC}}$}
    \STATE $d\leftarrow\textsc{LowMeanVAC}$
\ELSIF{$\rho>\eta_{\mathrm{frac}}$}
    \STATE $d\leftarrow\textsc{HighFrameAlertFraction}$
\ELSE
    \STATE $d\leftarrow\textsc{Pass}$
\ENDIF
\RETURN $d$, $L$, $R$, and the unbound action range
\end{algorithmic}
\end{algorithm}

\subsection{Frame Score Aggregation on Held-Out DROID Tasks}
We reuse the per-frame predictions from the 200/300 DROID localization-context ablation in Sec.~5.4 of the main paper. Each test triplet contains a clean clip, a same-action replacement, and a different-action replacement with one substituted frame. For each scoring method, we calculate the mean and the maximum of its eight frame scores. Direct uses the per-frame action cosine distance. Context uses the trained head's per-frame logits. Every score and aggregation pair receives its own clean calibration threshold.

Maximum aggregation preserves the sparse signal for both scorers. The context maximum identifies 298 of 300 different-action clips, with three clean alerts. The direct maximum identifies 288 with one clean alert. Mean VAC in main Table~4 pools frame features before comparing action representations, so its measurement is defined separately from the per-frame score means in Table~\ref{tab:app_aggregation_ablation}.

\begin{table*}[!t]
\centering\small
\begin{tabular*}{\textwidth}{@{\extracolsep{\fill}}lrrrr@{}}
\toprule
\textbf{Scoring and aggregation} & \textbf{Clean alerts} & \textbf{Same-action alerts} & \textbf{Different-action detections} & \textbf{Context-max gain, 95\% CI} \\
\midrule
Direct, mean & 1 & 1 & 103 & 59.3--70.3 \\
Direct, max & 1 & 1 & 288 & 1.7--5.3 \\
Context, mean & 1 & 1 & 0 & 98.3--100.0 \\
Context, max & 3 & 3 & 298 & -- \\
\bottomrule
\end{tabular*}
\caption{\textbf{Frame scoring and temporal aggregation on DROID.} Each condition contains 300 test clips from the localization-context ablation. Thresholds use 200 independent clean calibration tasks with a 1\% target false-alarm rate. The paired bootstrap interval estimates the detection-rate difference between Context-max and each row in percentage points.}
\label{tab:app_aggregation_ablation}
\end{table*}

\subsection{Related Work}
\label{app:related_work}
\paragraph{Embodied datasets and provenance.}
LIBERO and DROID provide paired visual observations and robot actions for simulated and real-world manipulation, respectively~\cite{liu2023libero,khazatsky2024droid}. Open X-Embodiment brings together robot trajectories from multiple sources~\cite{open_x_embodiment_collaboration2024open}. These datasets make it possible to share demonstrations beyond the system that recorded them. Work on media provenance describes ways to associate content with source information using metadata, watermarking, and cryptographic checks~\cite{england2021amp,simmons2024interoperable}. For an embodied trajectory, an additional question is whether the action record still agrees with the visual record associated with it at publication. SafeTraj addresses this question on aligned intervals that retain a visual carrier for the preceding recorded actions.

\paragraph{Visual watermark recovery and temporal localization.}
VideoSeal studies learned watermark embedding and recovery under video processing, including codecs~\cite{fernandez2024video}. SPDMark studies multi-key video watermarking and temporal tamper localization, and WaTeRFlow uses flow consistency to support watermark recovery after image-to-video conversion~\cite{Fares_2026_CVPR,Jeong_2026_CVPR}. SafeTraj uses frame recovery and localization to test a cross-modal association. The verifier compares information recovered from observed frames with the accompanying action representation. It reports frame-level anomalies against that action representation, and the causal binding identifies the corresponding action interval.

\paragraph{Cross-modal correspondence and action encoding.}
SepVAMark studies watermarking for visual--audio correspondence~\cite{zhang2025sepvamark}. In the embodied setting, SafeTraj embeds a representation of a completed action chunk into subsequent frames. The main paper also adapts VideoSeal to the task by encoding raw or quantized action records as binary digests. Those baselines compare the recovered digest with a digest computed from the candidate actions. SafeTraj compares learned continuous representations and uses per-frame action consistency together with visual context for localization. The experiments compare these systems through their measured detection, false alarms, localization, and visual fidelity.

\end{document}